\documentclass[sigconf, nonacm]{acmart}

\usepackage{booktabs}
\usepackage{graphicx}
\usepackage{multirow}
\usepackage{amsmath}
\usepackage{pifont}
\begin{document}
\title{TraffiCL: Regime-Aware Continual Learning for Traffic Forecasting}
\author{Lilin Chen}
\affiliation{%
    \institution{The School of Civil and Transportation Engineering, Guangzhou University}
    \city{Guangzhou}
    \country{China}
}
\email{32316160093@e.gzhu.edu.cn}
\author{Weiying Chen}
\affiliation{%
    \institution{The School of Intelligent Systems Engineering, \\  Shenzhen Campus of Sun Yat-sen University}
    \city{Shenzhen 518107}
    \country{China}
}
\email{chenwy269@mail2.sysu.edu.cn}

\author{Bogen Lin}
\affiliation{%
    \institution{The School of Civil and Transportation Engineering, Guangzhou University}
    \city{Guangzhou}
    \country{China}
}
\email{32416200024@e.gzhu.edu.cn}

\author{Hao Xue}
\authornote{Corresponding author.}
\affiliation{%
    \institution{The Hong Kong University of Science and Technology (Guangzhou)}
    \city{Guangzhou}
    \country{China}
}
\email{haoxue@hkust-gz.edu.cn}

\begin{abstract}

Large-scale transportation systems continuously generate streams of spatiotemporal data whose distributions evolve over time. Learning from such evolving data requires forecasting models to adapt to emerging traffic patterns while preserving and reusing historical knowledge. This is particularly challenging because traffic dynamics exhibit both non-stationarity and recurrence, where similar global traffic regimes may reappear after long intervals while exhibiting different local operating states. Existing continual learning approaches primarily focus on mitigating catastrophic forgetting, while task-specific parameter expansion can increase model complexity and limit knowledge reuse across recurring distributions. To address these challenges, we propose \textbf{TraffiCL}, a regime-aware continual learning framework for long-term traffic forecasting. TraffiCL employs a shared Transformer-based forecasting backbone and a hierarchical domain--state routing mechanism to distinguish global traffic regimes from local operating states. Dynamically expandable yet capacity-bounded experts enable selective knowledge reuse and distribution-specific adaptation while controlling model growth. Furthermore, task-balanced historical replay and teacher-guided knowledge retention support continual adaptation and mitigate catastrophic forgetting. We evaluate TraffiCL on eight heterogeneous real-world traffic datasets spanning diverse transportation systems, temporal resolutions, spatial scales, and forecasting horizons. Experimental results averaged over five random seeds (42--46) demonstrate that TraffiCL reduces the dataset-averaged normalized MAE by approximately 5.8\% compared with InfLoRA, the strongest continual learning baseline in terms of average normalized MAE across the eight datasets.

\end{abstract}

\maketitle
\noindent Code: \url{https://github.com/Lilin-Chen/TraffiCL}

\section{INTRODUCTION}
\label{sec:introduction}

Modern transportation systems rely on continuously collected spatio-temporal data to support traffic forecasting, network monitoring, and operational decision-making. Roadside sensors, metro stations, and other transportation facilities generate large volumes of time-indexed observations that reflect the evolving conditions of urban mobility networks. These observations form heterogeneous traffic data streams with different temporal resolutions, spatial scales, and statistical characteristics. For a forecasting system operating over extended periods, newly arriving observations must be incorporated into the predictive model while maintaining its ability to serve previously encountered traffic conditions. Consequently, traffic forecasting is not merely a problem of learning spatial and temporal dependencies from a fixed dataset, but also a problem of continuously maintaining predictive knowledge over evolving spatio-temporal data streams.

Existing traffic forecasting methods have extensively investigated the representation of spatial and temporal dependencies. Spatio-temporal graph neural networks, including DCRNN, STGCN, and AGCRN, exploit structural relationships among traffic entities to improve forecasting accuracy \cite{li2018dcrnn,yu2018stgcn,bai2020agcrn}. More recent systems, such as BigST, further address the computational challenges of forecasting over large-scale transportation networks \cite{han2024bigst}. Meanwhile, Transformer-based methods, including PatchTST and iTransformer, provide flexible representations for modeling temporal dependencies \cite{nie2023patchtst,liu2024itransformer}. Despite their effectiveness, these methods are generally developed and evaluated under offline training settings, where model parameters are learned from historical observations and subsequently applied to future data. When traffic distributions evolve, previously trained models may become less representative of current conditions, requiring periodic model updates or retraining. Maintaining forecasting performance over long-running data streams therefore introduces challenges beyond the predictive capacity of individual forecasting architectures.

Traffic data exhibit non-stationary yet recurring distributions, as travel demand and network conditions evolve while previously observed traffic patterns may reappear over time \cite{jiang2022gnntraffic,chen2021trafficstream}. Such recurrence highlights the need to preserve and reuse historical knowledge during continual forecasting. To address evolving traffic distributions, TrafficStream introduces continual learning into streaming traffic forecasting \cite{chen2021trafficstream}, while TEAM considers network topology evolution through adaptive model updates and historical knowledge consolidation \cite{kieu2024team}. More broadly, continual learning methods mitigate catastrophic forgetting through historical replay and regularization \cite{kirkpatrick2017ewc,lopez2017gem,buzzega2020dark,wang2024clsurvey}, while L2P, CODA-Prompt, MEMO, and InfLoRA explore prompt-based and parameter-efficient adaptation \cite{wang2022l2p,smith2023coda,zhou2023memo,liang2024inflora}. Recent studies further investigate dynamic capacity allocation and expert expansion for sequential learning \cite{wang2026scope,ye2025dynamic,zhai2026step}. However, these approaches primarily emphasize adaptation and knowledge preservation rather than explicitly organizing recurring traffic distributions for hierarchical knowledge reuse under bounded model capacity.

Long-running spatio-temporal forecasting systems face three key challenges when learning from evolving traffic data streams. \textbf{First, distribution-aware knowledge identification} requires distinguishing newly emerging traffic patterns from previously encountered regimes based on their representations rather than chronological task identities. \textbf{Second, hierarchical knowledge organization and reuse} requires capturing both global traffic regimes and local operating states to facilitate knowledge sharing across related distributions. \textbf{Third, sustainable model adaptation} requires preserving historical forecasting knowledge while incorporating new information under limited replay storage and bounded model capacity. Addressing these challenges calls for a regime-aware continual forecasting framework that supports selective knowledge reuse and controlled adaptation over time.

\begin{figure}[t]
    \centering
    \IfFileExists{figure/Fig1.pdf}{%
        \includegraphics[width=\columnwidth,trim=18pt 14pt 18pt 14pt,clip]{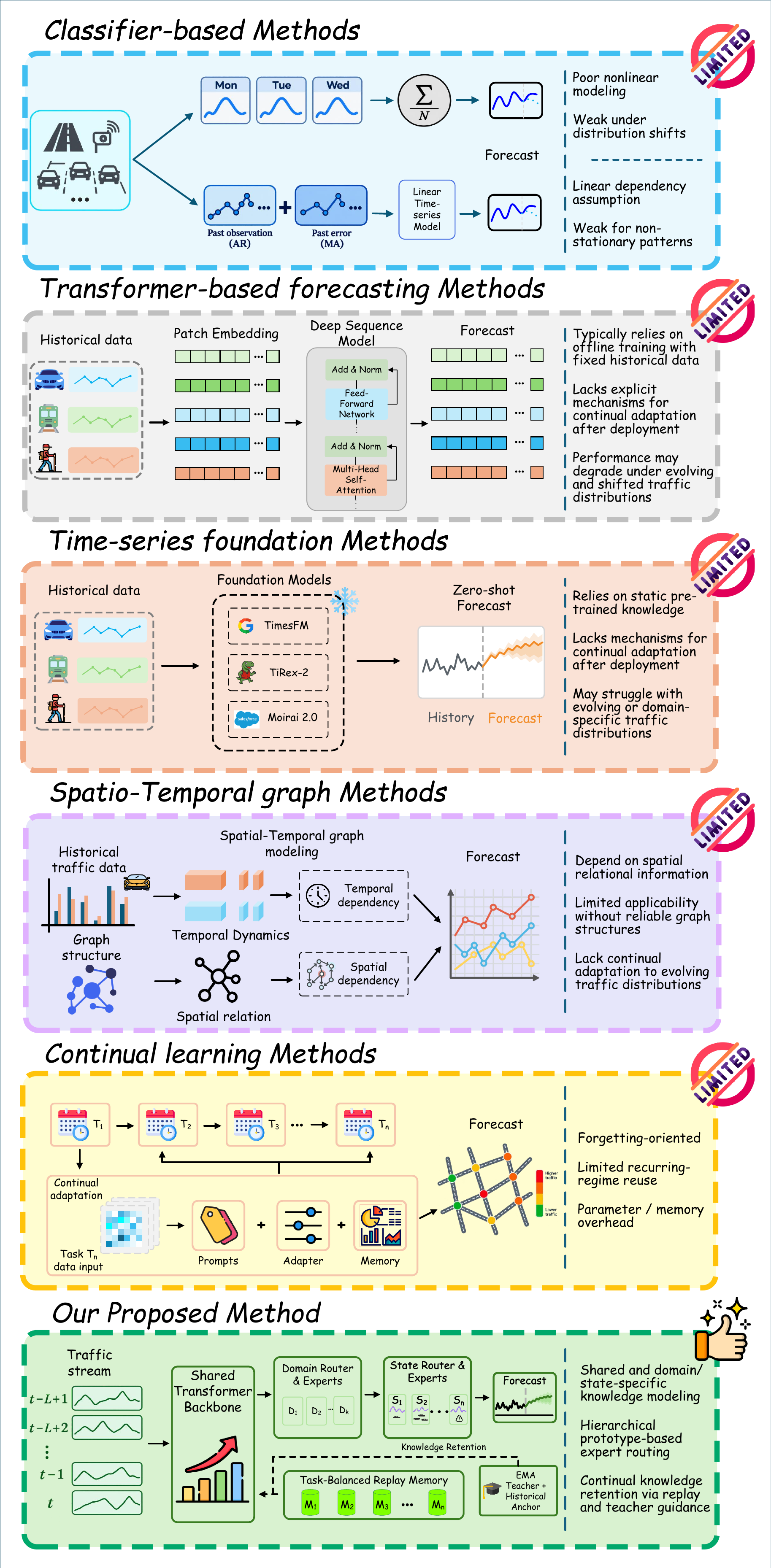}%
    }{\fbox{\parbox[c][35mm][c]{.88\columnwidth}{\centering Missing figure\\Upload \texttt{figure/Fig1.pdf}}}}
    \caption{Overview of existing traffic forecasting paradigms and the proposed TraffiCL framework.}
    \Description{Overview comparing existing traffic forecasting paradigms with the proposed TraffiCL framework.}
    \label{fig:intro_overview}
\end{figure}

To address these challenges, we propose \textbf{TraffiCL}, a regime-aware continual learning framework for forecasting over evolving traffic data streams. As illustrated in Fig.~\ref{fig:intro_overview}, TraffiCL integrates a shared forecasting backbone, hierarchical domain--state routing, and bounded adaptive experts to organize and reuse knowledge across recurring traffic distributions. The hierarchical routing mechanism distinguishes global traffic regimes from local operating states, enabling selective reuse of previously acquired knowledge. Meanwhile, capacity-bounded experts accommodate emerging traffic patterns without unrestricted model expansion. Task-balanced replay and teacher-guided knowledge retention further support continual adaptation while preserving historical forecasting capabilities. Experiments on eight heterogeneous real-world traffic datasets, together with component ablation and hyperparameter sensitivity analyses, evaluate the effectiveness of the proposed framework.

Our main contributions are summarized as follows:
\begin{itemize}
    \item We investigate long-term traffic forecasting from the perspective of evolving spatio-temporal data streams and characterize the challenges arising from non-stationary yet recurring traffic distributions. We emphasize distribution-aware knowledge identification, hierarchical knowledge reuse, and sustainable adaptation across sequential traffic tasks.

    \item We propose \textbf{TraffiCL}, a regime-aware continual forecasting framework that integrates shared Cross-Node Transformer representations with hierarchical domain--state routing and capacity-bounded adaptive experts. The framework organizes forecasting knowledge according to learned traffic regimes and supports selective reuse across temporally separated but distributionally related observations.

    \item We develop a continual knowledge-retention mechanism combining task-balanced historical replay and teacher-guided supervision. We evaluate the framework across eight heterogeneous traffic datasets and analyze its forecasting accuracy, backward transfer, component contributions, and hyperparameter sensitivity.
\end{itemize}

\section{RELATED WORK}
\label{sec:related_work}

\subsection{Traffic Forecasting}

Traffic forecasting has evolved from modeling traffic dynamics over predefined spatial structures to learning increasingly flexible spatial--temporal dependencies from data. Early graph-based models, such as DCRNN and STGCN, introduced graph neural networks to jointly capture temporal dynamics and spatial interactions among traffic nodes \cite{li2018dcrnn,yu2018stgcn}. Subsequent studies relaxed the reliance on fixed graph structures by learning adaptive or latent spatial dependencies, as exemplified by Graph WaveNet, AGCRN, and MTGNN \cite{wu2019graphwavenet,bai2020agcrn,wu2020mtgnn}. More recent methods further model the time-varying nature of traffic interactions through dynamic graph construction, with D2STGNN explicitly capturing evolving spatial dependencies across time \cite{shao2022d2stgnn}. To improve scalability, BigST introduces a linear-complexity spatio-temporal graph network that efficiently captures long-range dependencies in large-scale road networks \cite{han2024bigst}. Meanwhile, Transformer-based forecasting models, including PatchTST and iTransformer, have shifted increasing attention toward long-range temporal dependency modeling \cite{nie2023patchtst,liu2024itransformer}. Despite these advances in spatial--temporal representation learning, most existing approaches remain based on offline training, where a model is learned from a fixed historical distribution and then directly applied to future data. This setting provides limited support for long-term deployment in which traffic distributions continuously evolve and previously encountered patterns may recur.

\subsection{Continual Learning}

Continual learning aims to acquire knowledge from sequential data while mitigating catastrophic forgetting. A central challenge is to balance the stability of previously learned knowledge with the plasticity required to adapt to new tasks. Replay-based methods such as GEM and Dark Experience Replay preserve historical information through representative memories \cite{lopez2017gem,buzzega2020dark}, while recent parameter-efficient approaches reduce interference through prompts, specialized representations, and low-rank adaptation. However, the effectiveness of replay also depends on how well limited memory resources represent previously encountered data distributions. Representative methods include L2P and CODA-Prompt \cite{wang2022l2p,smith2023coda}, MEMO \cite{zhou2023memo}, and InfLoRA \cite{liang2024inflora}. More recent studies further investigate adaptive capacity allocation, expert expansion, and plasticity preservation to improve long-term scalability and knowledge reuse \cite{wang2026scope,ye2025dynamic,zhai2026step,mao2026pacp}. Beyond controlling interference and model growth, effective continual adaptation also requires identifying which historical knowledge remains relevant to incoming data. However, these methods are largely developed for generic continual-learning settings and typically organize adaptive knowledge around task sequences rather than the recurring distributional structures inherent in traffic streams.

\subsection{Continual and Online Forecasting}

Recent studies have extended continual and online learning to non-stationary time-series forecasting. FSNet introduces complementary fast and slow learners for online adaptation \cite{pham2023fsnet}, while OneNet dynamically ensembles forecasting models under concept drift \cite{zhang2023onenet}. Proceed proactively estimates distribution shifts and adapts forecasting models accordingly \cite{zhao2025proceed}. In traffic forecasting, TrafficStream applies continual learning to streaming traffic data \cite{chen2021trafficstream}, DOL performs distribution-aware online adaptation for urban spatio-temporal streams \cite{wang2025dol}, and Expand and Compress investigates parameter-efficient continual adaptation for spatio-temporal graph forecasting \cite{chen2025eac}. TEAM further addresses evolving road-network topologies through a Wasserstein-based continual learning mechanism that identifies stable and changing traffic nodes for historical knowledge preservation and selective model updates \cite{kieu2024team}. These studies demonstrate the importance of adapting traffic forecasting models to evolving temporal distributions and network structures. However, their primary focus remains on online parameter updates, historical knowledge retention, or adaptation to newly arriving data, with limited explicit modeling of recurring traffic regimes for structured knowledge reuse. In contrast, \textbf{TraffiCL} explicitly models the recurring nature of traffic dynamics and organizes historical knowledge through hierarchical regime routing and a bounded expert pool, enabling selective reuse when related traffic regimes reappear.

\section{METHODOLOGY}
\label{sec:methodology}

\begin{figure*}[t]
    \centering
    \IfFileExists{figure/Fig2.pdf}{%
        \includegraphics[width=\textwidth,trim=14pt 12pt 14pt 12pt,clip]{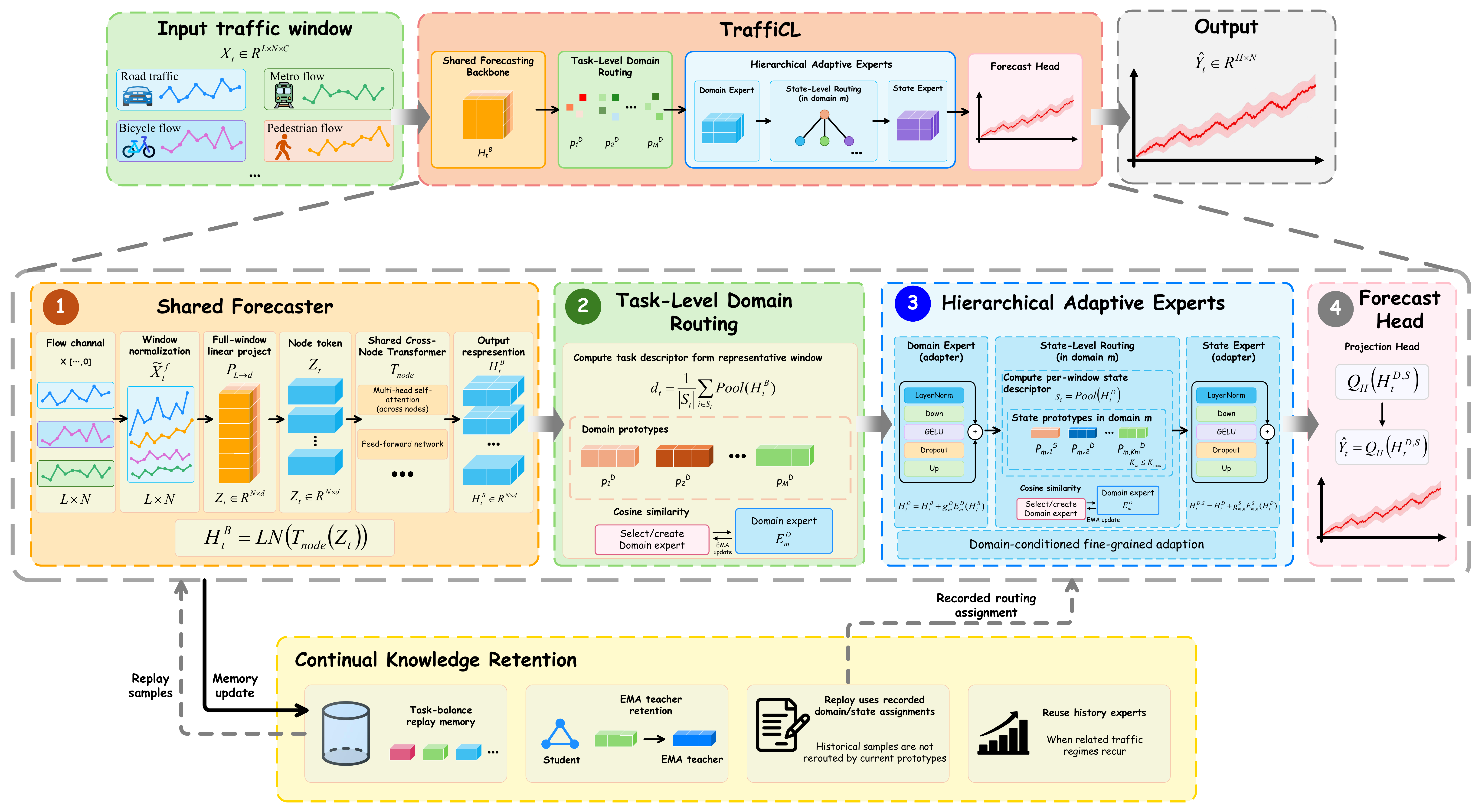}%
    }{\fbox{\parbox[c][45mm][c]{.88\textwidth}{\centering Missing framework figure\\Upload \texttt{figure/Fig2.pdf}}}}
    \caption{
        Overview of the proposed TraffiCL framework.
The upper panel illustrates the overall forecasting pipeline, while the
middle panel details the shared forecasting backbone, hierarchical domain--state routing and adaptation, and the forecasting head.
The bottom panel presents the continual knowledge retention mechanism.
A detailed illustration of this mechanism is provided in Fig.~\ref{fig:knowledge_retention}.
    }
    \Description{
        Overview of TraffiCL, including the shared forecasting backbone,
        task-level domain routing, hierarchical adaptive experts,
        forecasting head, and continual knowledge retention.
    }
    \label{fig:trafficl_framework}
\end{figure*}

\subsection{Problem Formulation}
\label{sec:problem_formulation}

We consider a continual stream of $T$ traffic forecasting tasks,
$\mathcal{T}=\{\mathcal{T}_1,\ldots,\mathcal{T}_T\}$.
Each task belongs to a physical dataset $r(t)$ and contains a temporally ordered traffic segment. Tasks preserve chronological order within each dataset; the multi-dataset stream follows the fixed dataset order specified in the experimental protocol. For an active task, an input window is
$\mathbf X_t\in\mathbb R^{L\times N_t\times C}$, where $L$ is the history length, $N_t$ is the number of available traffic entities, and $C$ is the number of input features. The model predicts
$\widehat{\mathbf Y}_t\in\mathbb R^{H\times N_t}$
for the next $H$ time steps. The input length and forecasting horizon may differ across datasets. After learning task $t$, the parameters are updated from $\theta_{t-1}$ to $\theta_t$. Future tasks are unavailable during this update, and only a bounded collection of samples from each historical task is retained.

New-task domain assignments are determined from observed training representations rather than a task label. Task identifiers are nevertheless retained as bookkeeping information: historical-task evaluation restores the domain assignment recorded when the task was learned, and replay restores stored routing assignments. State selection during historical evaluation remains adaptive within the recorded domain. This distinction specifies the information used by the implemented evaluation protocol.

\subsection{Overview}
\label{sec:overview}

TraffiCL combines a shared forecasting backbone, hierarchical domain--state adapters, prototype-based routing, and continual knowledge retention, as illustrated in Fig.~\ref{fig:trafficl_framework}. The backbone produces node representations $\mathbf H_i^B$ for each window $i$. At the start of a new task, a descriptor aggregated from its training windows selects a domain $m_t$. A gated residual domain adapter produces $\mathbf H_i^D$; a window-specific state $n_i$ then selects a second gated residual adapter to produce $\mathbf H_i^{D,S}$. The prediction head maps these representations to the forecasting horizon and restores both the window statistics and the dataset training scale. During continual updates, task-balanced replay and teacher-guided retention preserve historical forecasting behavior. The following subsections define these operations separately.

\subsection{Shared Forecasting Backbone}
\label{sec:backbone}

Given a batch of traffic observations $\mathbf X_t\in\mathbb R^{B\times L\times N_t\times C}$, where $B$, $L$, $N_t$, and $C$ denote the batch size, historical input length, number of traffic entities, and input channels, respectively, we extract the traffic-flow channel as $x^{\mathrm{raw}}_{b\ell n}=X_{b\ell n,0}$. To accommodate differences in numerical scales across heterogeneous traffic datasets, we first perform dataset-level standardization using the mean $a_r$ and standard deviation $c_r$ of each physical dataset $r$. These statistics are estimated from valid raw targets in the first training task, using at most 20,000 evenly spaced training windows with a variance floor of $10^{-6}$. Once initialized, the statistics remain fixed throughout the corresponding continual stream and are applied consistently to both input observations and supervised targets. This provides a unified numerical scale for each dataset without introducing information from future tasks.

To further account for variations in traffic magnitude and temporal fluctuations, we apply window-level normalization independently to each sample and traffic node. Unlike dataset-level standardization, which maintains a fixed reference scale, window-level normalization captures the local statistical characteristics of individual historical sequences. Specifically, the two normalization operations are defined as
\begin{equation}
\begin{aligned}
u_{b\ell n}
  &= (x^{\mathrm{raw}}_{b\ell n}-a_r)/c_r,\\
\mu_{bn}
  &= \frac{1}{L}\sum_{\ell=1}^{L}u_{b\ell n},\\
s_{bn}
  &= \sqrt{\frac{1}{L}\sum_{\ell=1}^{L}
       (u_{b\ell n}-\mu_{bn})^2+\epsilon_w},\\
\widetilde u_{b\ell n}
  &= (u_{b\ell n}-\mu_{bn})/s_{bn},
\end{aligned}
\label{eq:window_normalization}
\end{equation}
where $\epsilon_w=10^{-5}$ ensures numerical stability. The window mean is detached during optimization, while the corresponding statistics are retained for reconstructing the forecasting outputs. This hierarchical normalization reduces differences in traffic scales while preserving relative temporal variations within each observation window. Both normalization stages are independent of the test-target statistics used for performance evaluation.

The normalized historical observations are subsequently transformed into node-level feature representations. Rather than treating individual timestamps as separate Transformer tokens, we encode the complete historical window of each traffic node into a single embedding. For sample $b$ and node $n$, the normalized sequence $\widetilde{\mathbf u}_{b,:,n}\in\mathbb R^L$ is projected into a $d$-dimensional representation:
\begin{equation}
\mathbf z_{bn}
 =\mathbf W_L\widetilde{\mathbf u}_{b,:,n}+\mathbf b_L,
\qquad
\mathbf Z_t\in\mathbb R^{B\times N_t\times d}.
\label{eq:node_token_projection}
\end{equation}
where $\mathbf W_L\in\mathbb R^{d\times L}$ and $\mathbf b_L\in\mathbb R^d$ denote the learnable projection parameters. Since input lengths may differ across traffic datasets, a separate persistent projection is maintained for each input length, while the subsequent Transformer encoder is shared across the continual stream. This design integrates temporal information into node tokens and enables the model to learn relationships among traffic entities.

The projected node tokens are processed by a two-layer Cross-Node Transformer, where multi-head self-attention operates along the traffic-node dimension. Each node aggregates information from other traffic entities according to their learned representations, allowing the model to capture cross-node dependencies conditioned on historical temporal patterns. Unlike graph-based approaches that rely on predefined spatial adjacency matrices, the Cross-Node Transformer learns these relationships directly from the observed node representations. The encoder output is further normalized to obtain the shared representation $\mathbf H_t^B=\operatorname{LN}(\mathcal T_{\mathrm{node}}(\mathbf Z_t))$, where $\mathcal T_{\mathrm{node}}$ denotes the shared Transformer encoder. The resulting features $\mathbf H_t^B\in\mathbb R^{B\times N_t\times d}$ are subsequently provided to the hierarchical domain and state experts for distribution-specific adaptation.

After hierarchical adaptation, the refined representation $\mathbf H_t^{D,S}$ is mapped to future traffic predictions through a horizon-specific linear forecasting head. The predictions are first generated in the window-normalized space and then reconstructed by reversing both window-level normalization and dataset-level standardization:
\begin{equation}
\begin{aligned}
v_{bhn}
 &=\left(\mathbf W_H\mathbf H^{D,S}_{bn,:}
          +\mathbf b_H\right)_h,\\
\widehat y^{\mathrm{raw}}_{bhn}
 &=\max\!\left\{0,\,
 c_r(s_{bn}v_{bhn}+\mu_{bn})+a_r\right\}.
\end{aligned}
\label{eq:forecast_decode}
\end{equation}
where $\mathbf W_H\in\mathbb R^{H\times d}$ and $\mathbf b_H\in\mathbb R^H$ denote the learnable horizon-specific projection parameters. The first inverse transformation restores local traffic magnitude and variation, while the second recovers the original dataset scale. Nonnegative clipping is applied during validation and inference, whereas training uses unclipped predictions in the dataset-standardized target space to preserve optimization gradients. The forecasting head generates predictions directly without a persistence-based shortcut, which is used only as a reference for evaluating forecasting Skill.

\subsection{Hierarchical Adaptive Experts}
\label{sec:experts}

TraffiCL maintains a domain-adapter bank and multiple domain-conditioned state-adapter banks to perform hierarchical adaptation of the shared traffic representations. Each expert is implemented as a lightweight bottleneck adapter that transforms the input representation through a low-dimensional feature space. Given a hidden representation $\mathbf h\in\mathbb R^d$, the adapter first applies layer normalization and a linear down-projection, followed by GELU activation, dropout, and an up-projection to the original feature dimension. The transformation is formulated as
\begin{equation}
\begin{aligned}
\mathbf h_{\downarrow}
&=\mathbf W_{\downarrow}\operatorname{LN}(\mathbf h)
+\mathbf b_{\downarrow},\\
A(\mathbf h)
&=\mathbf W_{\uparrow}
\operatorname{Dropout}\left(
\operatorname{GELU}(\mathbf h_{\downarrow})
\right)+\mathbf b_{\uparrow}.
\end{aligned}
\label{eq:bottleneck_adapter}
\end{equation}
where $\mathbf W_{\downarrow}\in\mathbb R^{d_b\times d}$ and $\mathbf W_{\uparrow}\in\mathbb R^{d\times d_b}$ denote the down-projection and up-projection matrices, respectively, and $d_b$ represents the bottleneck dimension. Both the up-projection weights and bias are initialized to zero, ensuring that newly allocated adapters initially produce zero corrections. The adapter output is incorporated through an external residual connection, allowing distribution-specific adjustments to be learned while preserving the incoming representation at initialization.

\paragraph{\textbf{(1) Domain-Level Adaptation.}}

Given the shared backbone representation $\mathbf H_i^B$ of traffic window $i$, TraffiCL first performs domain-level adaptation using the domain expert selected by the domain router. The domain-adapter bank is denoted by $\mathcal E^D=\{A_1^D,\ldots,A_M^D\}$, where $M\leq M_{\max}$ specifies the number of available domain experts. For each continual task $\mathcal T_t$, the domain router determines a domain index $m=m_t$ based on the task-level traffic representation. The selected domain expert is then applied to the corresponding traffic windows through a gated residual transformation:
\begin{equation}
\mathbf H_i^D
=\mathbf H_i^B+
\operatorname{sigmoid}(\gamma_m^D)
A_m^D(\mathbf H_i^B).
\label{eq:domain_expert}
\end{equation}
where $A_m^D(\cdot)$ denotes the selected domain adapter and $\gamma_m^D$ is its learnable scalar gate logit. The sigmoid transformation constrains the gate value between zero and one, regulating the contribution of the domain-specific correction to the shared representation. The resulting scalar is broadcast across traffic nodes and hidden dimensions, and each gate is initialized to $-2$ to limit its initial residual contribution. Notably, the gate regulates the magnitude of the selected expert output rather than determining which expert is activated. Expert selection is performed separately by the prototype-based routing mechanism described in Section~\ref{sec:routing}. The resulting domain-adapted representation $\mathbf H_i^D$ captures traffic characteristics associated with the selected domain and serves as the input for subsequent state-level routing and adaptation.

\paragraph{\textbf{(2) State-Level Adaptation.}}

After domain adaptation, TraffiCL further refines the representation using a state expert selected within the corresponding domain. Each domain $m$ maintains an independent state-adapter bank $\mathcal E_m^S=\{A_{m,1}^S,\ldots,A_{m,K_m}^S\}$, where $K_m\leq K_{\max}$. Unlike domain selection, which is performed at the task level, state selection operates independently for each traffic window. Consequently, windows associated with the same domain may activate different state experts according to their local traffic characteristics. For window $i$, the selected state index $n_i$ determines the corresponding adapter, and the domain-adapted representation is refined as
\begin{equation}
\mathbf H_i^{D,S}
=\mathbf H_i^D+
\operatorname{sigmoid}(\gamma_{m,n_i}^S)
A_{m,n_i}^S(\mathbf H_i^D).
\label{eq:state_expert}
\end{equation}
where $A_{m,n_i}^S(\cdot)$ represents the selected state adapter and $\gamma_{m,n_i}^S$ denotes its learnable scalar gate logit. Similar to domain adaptation, the gate is initialized to $-2$ and controls the magnitude of the state-specific residual correction. Importantly, state adaptation operates on $\mathbf H_i^D$ rather than directly on the backbone output $\mathbf H_i^B$. This sequential structure enables traffic windows to share domain-level knowledge while receiving different state-specific adjustments within the same domain. The resulting representation $\mathbf H_i^{D,S}$ is subsequently passed to the forecasting head to generate future traffic-flow predictions.

The domain and state adapter banks are dynamically expandable under bounded capacity constraints. When an incoming traffic representation cannot be adequately matched to existing experts, the routing mechanism may allocate a new adapter if the corresponding capacity remains available. Newly allocated adapters employ zero-initialized up-projections to preserve the incoming representation before additional corrections are learned. The domain bank is bounded by $M_{\max}$, while each domain-conditioned state bank is bounded by $K_{\max}$. Once these limits are reached, existing experts are reused instead of introducing additional model parameters.

\subsection{Hierarchical Regime Routing}
\label{sec:routing}

TraffiCL employs a hierarchical prototype-based routing mechanism to determine which domain and state experts are activated for incoming traffic observations. The routing process operates at two different levels. Domain routing identifies the traffic domain associated with the current continual task, while state routing further distinguishes local operating states within the selected domain. Both routing levels rely on representation similarity rather than explicit task identities, allowing previously learned experts to be reused when related traffic patterns reappear.

\paragraph{\textbf{(1) Task-Level Domain Routing.}}

Given an incoming continual task $\mathcal T_t$, the domain router first constructs a task-level descriptor using shared backbone representations. Let $\mathcal S_t$ denote the set of representative traffic windows selected from the current task. For each window $i\in\mathcal S_t$, the backbone representation $\mathbf H_i^B$ is aggregated across traffic nodes through a pooling operation. The resulting task-level domain descriptor is computed as
\begin{equation}
\mathbf d_t
=
\frac{1}{|\mathcal S_t|}
\sum_{i\in\mathcal S_t}
\operatorname{Pool}(\mathbf H_i^B),
\label{eq:domain_descriptor}
\end{equation}
where $\operatorname{Pool}(\cdot)$ denotes mean pooling along the node dimension. Aggregating representations across representative windows provides a task-level description of the observed traffic patterns, which is used to identify the corresponding domain expert.

The descriptor is compared with the stored domain prototypes using cosine similarity. For a domain prototype $\mathbf p_m^D$, the similarity is expressed as
\begin{equation}
s_m^D
=
\frac{\mathbf d_t^\top\mathbf p_m^D}
{\|\mathbf d_t\|_2\|\mathbf p_m^D\|_2}.
\label{eq:domain_similarity}
\end{equation}
The router identifies the most similar domain prototype and reuses its associated expert when the similarity exceeds the domain threshold $\tau_D$. Otherwise, a new domain expert is allocated if the domain bank has not reached its maximum capacity $M_{\max}$. When no additional capacity is available, the closest existing domain expert is reused. The selected domain index $m_t$ is shared by the traffic windows of the current task and determines the domain-level adaptation described in Section~\ref{sec:experts}.

\paragraph{\textbf{(2) Window-Level State Routing.}}

After the selected domain expert transforms the backbone representation into $\mathbf H_i^D$, the state router further identifies the local operating state of each traffic window. Unlike the task-level domain router, state routing operates independently on individual windows and is restricted to the state-expert bank associated with the selected domain. For window $i$, the state descriptor is obtained by aggregating its domain-adapted representation across traffic nodes:
\begin{equation}
\mathbf s_i
=
\operatorname{Pool}(\mathbf H_i^D).
\label{eq:state_descriptor}
\end{equation}
The descriptor is subsequently compared with the state prototypes $\{\mathbf p_{m,1}^S,\ldots,\mathbf p_{m,K_m}^S\}$ associated with domain $m$. Following the same cosine-similarity criterion, the state router identifies the closest prototype and activates its corresponding state expert when the similarity exceeds the state threshold $\tau_S$. If no existing state sufficiently matches the current representation, a new state expert is allocated when the capacity constraint permits. Otherwise, the closest available state expert is reused.

Since state routing is performed independently for each window, different windows belonging to the same continual task may be assigned to different state experts. This allows the model to retain a shared domain-level representation while adapting to heterogeneous local traffic conditions. The selected state index $n_i$ determines the state adapter applied to $\mathbf H_i^D$, producing the final hierarchical representation $\mathbf H_i^{D,S}$ for forecasting.

\paragraph{\textbf{(3) Prototype Update.}}

To maintain representative descriptions of previously encountered traffic domains and states, TraffiCL progressively updates the stored prototypes during continual learning. When an existing expert is reused during training, its corresponding prototype is adjusted toward the current representation using an exponential moving average:
\begin{equation}
\mathbf p
\leftarrow
\operatorname{Norm}
\left(
(1-\rho)\mathbf p+\rho\mathbf q
\right),
\label{eq:prototype_update}
\end{equation}
where $\mathbf p$ denotes the historical prototype, $\mathbf q$ represents the current domain or state descriptor, and $\rho$ controls the prototype update rate. The normalization operator maintains the prototype in a normalized representation space. For newly allocated experts, the corresponding prototype is initialized from the current descriptor rather than updated from an existing historical prototype.

The prototype update mechanism allows stored domain and state representations to incorporate newly observed traffic characteristics while retaining information from earlier observations. Domain prototypes summarize task-level traffic patterns, whereas state prototypes describe finer-grained variations within their associated domains. Through this hierarchical organization, subsequent traffic tasks can retrieve and reuse existing experts according to representation similarity. Together with the bounded adapter banks, the routing mechanism supports knowledge reuse across recurring traffic patterns without requiring a separate expert for every continual task.

\begin{figure*}[t]
    \centering
    \includegraphics[
        width=\textwidth,
        trim=3pt 3pt 3pt 3pt,
        clip
    ]{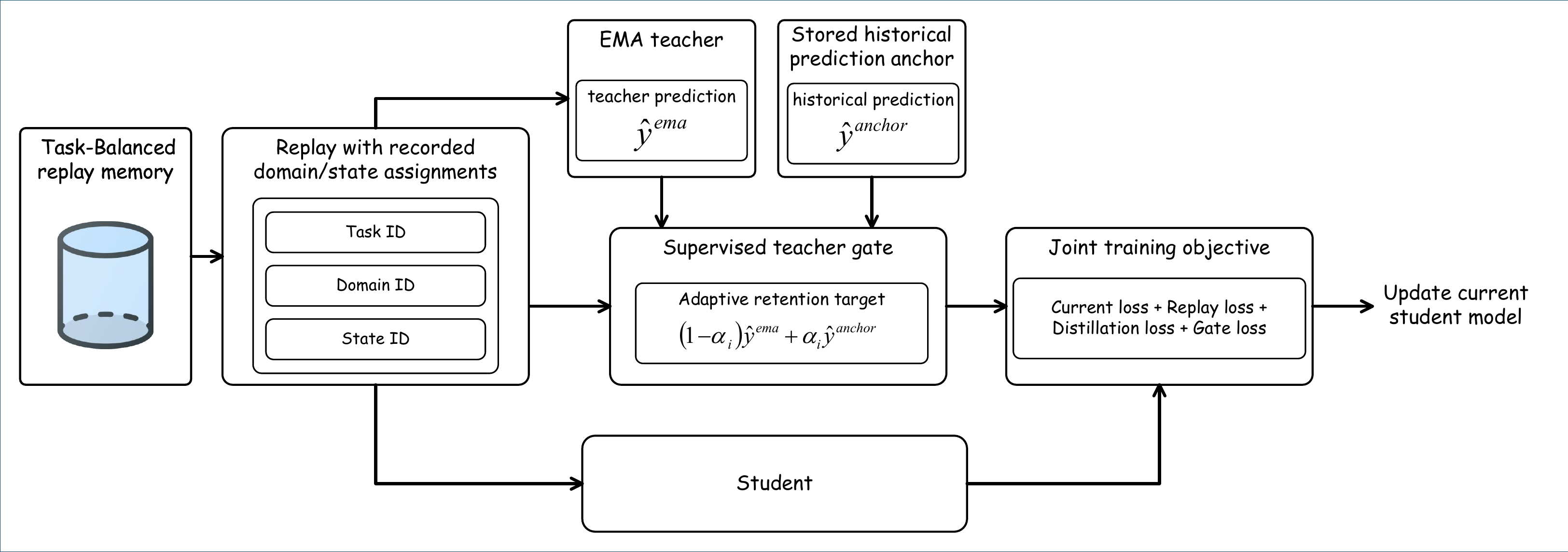}
    \caption{Overview of the continual knowledge retention mechanism in TraffiCL. Task-balanced replay memory preserves historical samples, domain and state assignments, and prediction anchors. An EMA teacher provides additional historical predictions, which are combined with stored anchors through a supervised teacher gate to construct adaptive retention targets. Replay and distillation losses jointly guide student model updates.}
    \Description{Framework of continual knowledge retention showing task-balanced replay, EMA teacher predictions, historical prediction anchors, supervised teacher gating, and student model updates.}
    \label{fig:knowledge_retention}
\end{figure*}

A task-balanced replay memory stores up to 64 samples per historical task together with available routing assignments and historical prediction anchors. Replay supervision uses each sample's physical-dataset standardizer. An EMA teacher supplies additional historical prediction targets. A learned teacher gate interpolates its predictions with stored historical anchors. This teacher gate is separate from the scalar gates of the domain and state adapters. The replay, distillation, and teacher-gate supervision losses are weighted by 0.5, 0.1, and 0.1, respectively, in addition to current-task supervision. Supervised and distillation losses use masked L1 error in the corresponding dataset-standardized target space.

The teacher's floating-point parameters follow
\begin{equation}
\theta_{\mathrm{teacher}}\leftarrow
\beta\theta_{\mathrm{teacher}}
 +(1-\beta)\theta_{\mathrm{student}},
\qquad \beta=0.99.
\label{eq:teacher_ema}
\end{equation}
Here $\beta$ is the weight on the previous teacher parameters; it is distinct from the prototype update rate $\rho$, which weights a newly observed normalized descriptor.

\section{EXPERIMENT}
\label{sec:experiment}

\subsection{Experimental Setup}
\label{sec:experimental_setup}

\paragraph{\textbf{Datasets and Continual Protocol.}}
We evaluate TraffiCL on eight real-world traffic datasets, including Caltrans Bicycle and Caltrans Pedestrian \cite{caltrans_bicycle}, DC Nova \cite{dc_nova}, PVCGN Hangzhou and PVCGN Shanghai \cite{pvcgn_hangzhou}, Shanghai MetroFlow \cite{shanghai_metroflow}, Minneapolis I-94 \cite{minneapolis_i94}, and MTA Subway \cite{mta_subway,mta_subway_2025}. These datasets cover heterogeneous transportation systems with different temporal resolutions, spatial scales, and observation periods. To construct continual forecasting streams while preserving their original temporal characteristics, Caltrans Bicycle, Caltrans Pedestrian, DC Nova, PVCGN Hangzhou, PVCGN Shanghai, and Shanghai MetroFlow are organized into daily tasks, whereas Minneapolis I-94 and MTA Subway are divided into yearly tasks.

Within each task, target intervals are chronologically divided into training, validation, and test partitions with a ratio of 60\%, 20\%, and 20\%, respectively. Training samples are shuffled during optimization, while validation and test targets remain temporally separated from training targets. Tasks preserve chronological order within each dataset. The global stream concatenates Caltrans Bicycle, Caltrans Pedestrian, DC Nova, PVCGN Hangzhou, PVCGN Shanghai, Shanghai MetroFlow, Minneapolis I-94, and MTA Subway in that order. The verified run contains 1002 tasks, comprising 365, 365, 22, 25, 92, 121, 7, and 5 tasks from these datasets, respectively. In the metric definitions below, $T$ refers to the end of this complete global stream.

\paragraph{\textbf{Implementation Details.}}
TraffiCL employs a two-layer Cross-Node Transformer with a hidden dimension of 64, four attention heads, a feed-forward dimension of 128, and a dropout rate of 0.1. The bottleneck dimension of both domain and state experts is set to 16. The maximum numbers of domain experts and state experts within each domain are set to 8 and 9, respectively. Both routing levels use a cosine-similarity threshold of 0.85, while domain and state prototypes are updated with a rate of 0.1.

The model is trained for at most 20 epochs per task with a batch size of 64, a learning rate of $10^{-3}$, and a weight decay of $10^{-4}$. The verified V5 configuration uses masked MAE (L1) supervision in the dataset-standardized target space, with gradient clipping at a maximum norm of 1.0. Validation also uses MAE, with nonnegative projection applied before checkpoint selection. Early stopping uses a patience of 5 epochs and a minimum improvement threshold of $10^{-4}$. Replay retains up to 64 samples per historical task. The replay, distillation, and teacher-gate supervision weights are 0.5, 0.1, and 0.1; the EMA teacher decay is 0.99.

The TCL column in Table~\ref{tab:overall_performance} reports the mean results over five random seeds (42--46) at the end of the global continual stream. Evaluation metrics are first aggregated across tasks within each run, followed by the calculation of the mean and standard deviation across seeds. Only the mean values are presented in the table. The optional final replay-consolidation stage is excluded from the reported TCL performance matrix and its final metrics.

\begin{table*}[t]
\centering
\caption{Statistics and forecasting settings of the eight traffic datasets. Input and horizon are measured in time steps.}
\label{tab:dataset_settings}

\small
\renewcommand{\arraystretch}{1.15}

\begin{tabular*}{\textwidth}{@{\extracolsep{\fill}}lccccccc@{}}
\toprule
\textbf{Dataset} &
\textbf{Time Span} &
\textbf{Resolution} &
\textbf{Time Period} &
\textbf{Nodes} &
\textbf{Input} &
\textbf{Horizon} &
\textbf{Tasks} \\
\midrule

Caltrans Bicycle (CLB)
& 1 year
& 1 h
& 2023.01--2023.12
& 76
& 12
& 12
& 365 \\

Caltrans Pedestrian (CLP)
& 1 year
& 1 h
& 2023.01--2023.12
& 119
& 12
& 12
& 365 \\

DC Nova (DCN)
& 1 month
& 15 min
& 2010.01--2010.02
& 36
& 48
& 1
& 22 \\

PVCGN Hangzhou (PHZ)
& 1 month
& 15 min
& 2019.01--2019.01
& 80
& 4
& 4
& 25 \\

PVCGN Shanghai (PSH)
& 2 months
& 15 min
& 2016.07--2016.09
& 288
& 4
& 4
& 92 \\

Shanghai MetroFlow (MFL)
& 3 months
& 10 min
& 2017.05--2017.08
& 302
& 12
& 12
& 121 \\

MTA Subway (MTA)
& 5 years
& 1 h
& 2020.01--2025.12
& 425
& 12
& 12
& 5 \\

Minneapolis I-94 (I94)
& 6 years
& 1 h
& 2012.10--2018.09
& 1
& 12
& 12
& 7 \\

\bottomrule
\end{tabular*}

\end{table*}

\paragraph{\textbf{Baselines.}}
We compare TraffiCL with representative baselines from four categories. For continual learning, we include L2P \cite{wang2022l2p}, CODA-Prompt \cite{smith2023coda}, RanPAC \cite{mcdonnell2023ranpac}, MEMO \cite{zhou2023memo}, and InfLoRA \cite{liang2024inflora}, covering prompt-based, representation-based, memory-efficient, and parameter-efficient continual adaptation strategies. For conventional time-series forecasting, we consider Historical Average (HA), ARIMA, PatchTST \cite{nie2023patchtst}, iTransformer \cite{liu2024itransformer}, and Timer, which span classical statistical methods and modern Transformer-based forecasting architectures. We further evaluate the time-series foundation models TiREx-2 \cite{podest2026tirex2}, TimesFM \cite{Timesfm}, and Moirai 2.0 \cite{liu2026moirai2} under a zero-shot setting without continual adaptation. Finally, for datasets with reliable spatial graph structures, we additionally compare against DCRNN \cite{li2018dcrnn}, STGCN \cite{yu2018stgcn}, and AGCRN \cite{bai2020agcrn} to assess performance against dedicated spatio-temporal graph forecasting models.

\begin{table}[t]
\centering
\caption{Baseline models and their abbreviations.}
\label{tab:baseline_models}

\small
\setlength{\tabcolsep}{4pt}

\begin{tabular*}{\columnwidth}{@{\extracolsep{\fill}}ll@{}}
\toprule
\textbf{Model} & \textbf{Abbreviation} \\
\midrule

\multicolumn{2}{@{}l}{\textit{Continual Learning Methods}} \\
Learning to Prompt \cite{wang2022l2p} & L2P \\
CODA-Prompt \cite{smith2023coda} & COD \\
RanPAC \cite{mcdonnell2023ranpac} & RAN \\
MEMO \cite{zhou2023memo} & MEM \\
InfLoRA \cite{liang2024inflora} & INF \\ \hline

\addlinespace[3pt]
\multicolumn{2}{@{}l}{\textit{Conventional Forecasting Methods}} \\
Historical Average & HA \\
ARIMA & ARI \\
PatchTST \cite{nie2023patchtst} & PAT \\
iTransformer \cite{liu2024itransformer} & ITR \\
Timer \cite{liu2024timer} & TIM \\\hline

\addlinespace[3pt]
\multicolumn{2}{@{}l}{\textit{Time-Series Foundation Models}} \\
TiREx-2 \cite{podest2026tirex2} & TRX \\
TimesFM \cite{Timesfm} & TFM \\
Moirai 2.0 \cite{liu2026moirai2} & MOI \\ \hline

\addlinespace[3pt]
\multicolumn{2}{@{}l}{\textit{Spatio-Temporal Graph Models}} \\
DCRNN \cite{li2018dcrnn} & DCR \\
STGCN \cite{yu2018stgcn} & STG \\
AGCRN \cite{bai2020agcrn} & AGC \\ \hline

\addlinespace[3pt]
\multicolumn{2}{@{}l}{\textit{Our Proposed Method}} \\
\textbf{TraffiCL} & \textbf{TCL} \\

\bottomrule
\end{tabular*}

\end{table}

\paragraph{\textbf{Evaluation Metrics.}}
We distinguish original-unit errors recorded by the evaluator from the dimensionless errors used in the reported TCL column. Let $\Omega_j$ denote all valid test-target entries for task $j$, including the evaluated windows, forecast steps, and nodes, and let $M_j=|\Omega_j|$. Valid zero targets are included. Repeated targets in overlapping forecasting windows are counted for each forecast occurrence. Errors are summed over all batches and divided by the total number of valid entries. Define the population target statistics
\[
\bar y_j=\frac{1}{M_j}\sum_{u\in\Omega_j}y_u,
\qquad
\sigma_j^2=\frac{1}{M_j}
 \sum_{u\in\Omega_j}(y_u-\bar y_j)^2.
\]
These statistics come from the same task-specific test targets and validity mask as the evaluated errors; they are distinct from the training standardizer and input-window statistics.

Let $\widehat y_u^{(i)}$ be the raw prediction after learning global task $i$. Original-unit errors $R$ are converted to normalized errors $e$ separately for each test task:
\begin{equation}
\begin{aligned}
R^{\mathrm{MAE}}_{i,j}
 &=\frac{1}{M_j}\sum_{u\in\Omega_j}
       |y_u-\widehat y_u^{(i)}|,\\
R^{\mathrm{MSE}}_{i,j}
 &=\frac{1}{M_j}\sum_{u\in\Omega_j}
       (y_u-\widehat y_u^{(i)})^2,\\
e^{\mathrm{MAE}}_{i,j}
 &=R^{\mathrm{MAE}}_{i,j}/\sigma_j,\\
e^{\mathrm{MSE}}_{i,j}
 &=R^{\mathrm{MSE}}_{i,j}/\sigma_j^2.
\end{aligned}
\label{eq:forecast_error}
\end{equation}
The global evaluation output records $R$ in original units, while the TCL results apply the normalization in Eq.~\ref{eq:forecast_error} as post-processing. MAE and MSE refer to the resulting dimensionless errors. Normalization requires finite statistics with $\sigma_j>10^{-8}$ and $\sigma_j^2>10^{-8}$. These conditions are satisfied by all 1002 tasks across the five evaluated seeds (42--46). Lower normalized MAE and MSE indicate better accuracy.

The persistence baseline repeats the last observed raw flow of each node at every forecast step:
$\widehat y^{\mathrm{pers}}_{bhn}=x^{\mathrm{raw}}_{b,L,n}$.
Its raw MAE and the corresponding Skill are
\begin{equation}
\begin{aligned}
P_j
 &=\frac{1}{M_j}\sum_{u\in\Omega_j}
       |y_u-\widehat y_u^{\mathrm{pers}}|,\\
\mathrm{Skill}_{i,j}
 &=1-\frac{R^{\mathrm{MAE}}_{i,j}}{P_j},
 \qquad P_j>10^{-8}.
\end{aligned}
\label{eq:skill}
\end{equation}
Skill is undefined when the persistence denominator does not exceed $10^{-8}$. A positive value indicates improvement over persistence. Model and persistence errors use the same valid test-target entries.

Performance matrices use rows for completed training stages $i$ and columns for evaluation tasks $j$, with $j\le i$. Continual metrics are calculated separately for normalized MAE and normalized MSE; let $q\in\{\mathrm{MAE},\mathrm{MSE}\}$. Let
$\mathcal V_j^{(q)}=\{i:j\le i\le T,\ e^{(q)}_{i,j}\ \text{is finite}\}$.
Define $\mathcal J_F^{(q)}$ as the old tasks $j<T$ with a finite final error, and $\mathcal J_B^{(q)}$ as old tasks with both finite diagonal and final errors. Forget is
\begin{equation}
\begin{aligned}
\mathrm{Forget}^{(q)}
 &=\frac{1}{|\mathcal J_F^{(q)}|}
   \sum_{j\in\mathcal J_F^{(q)}} f_j^{(q)},\\
f_j^{(q)}
 &=\left[e^{(q)}_{T,j}
   -\min_{i\in\mathcal V_j^{(q)}}e^{(q)}_{i,j}\right]_+ ,
\end{aligned}
\label{eq:forget}
\end{equation}
where $[z]_+=\max(0,z)$. The historical minimum includes the final stage $T$, so an improvement at the end of the stream yields zero Forget rather than a negative value.

Backward transfer is
\begin{equation}
\mathrm{BWT}^{(q)}
 =\frac{1}{|\mathcal J_B^{(q)}|}
  \sum_{j\in\mathcal J_B^{(q)}}
   \left(e^{(q)}_{j,j}-e^{(q)}_{T,j}\right).
\label{eq:bwt}
\end{equation}
Positive BWT denotes a reduction in earlier-task error; negative BWT denotes degradation. When all entries are valid, both old-task denominators are $T-1$. The BWT values in the TCL column use normalized MAE, rather than MSE, Skill, or a relative percentage change.

For a dataset $r$, the reported forecasting metrics are equal-weight means of its finite task-level values:
\begin{equation}
\overline Q_{T,r}
 =\frac{1}{|\mathcal J_r^{Q}|}
   \sum_{j\in\mathcal J_r^{Q}}Q_{T,j},
\label{eq:task_metric_aggregation}
\end{equation}
where $Q$ is normalized MAE, normalized MSE, or Skill and $\mathcal J_r^{Q}$ contains the corresponding valid tasks belonging to $r$. Normalization and Skill are computed before this task-level averaging. This differs from pooling all observations or weighting tasks by their number of valid targets. Dataset-specific Forget and BWT use $\mathcal J_F^{(q)}\cap\{j:r(j)=r\}$ and $\mathcal J_B^{(q)}\cap\{j:r(j)=r\}$, respectively, while retaining the global endpoint $T$. Only the last task of the entire stream is excluded as a new task; the last task within every other dataset can still contribute as an old task. Undefined task-level metrics are excluded from aggregation.

\begin{table*}[t]
\centering
\caption{Reported forecasting and continual-learning performance across eight traffic datasets. TraffiCL (TCL) results are aggregated over five random seeds (42--46), with task-level metrics averaged within each run and mean and standard deviation calculated across seeds. The table presents the mean values. TCL's MAE and MSE are normalized per test task before equal-weight task averaging, while BWT is computed using normalized MAE. $\blacktriangledown$ indicates lower is better (MAE and MSE), while $\blacktriangle$ indicates higher is better (Skill and BWT). Bold values indicate the best reported performance, and slashes (/) denote unavailable or inapplicable results.}
\label{tab:overall_performance}

\scriptsize
\setlength{\tabcolsep}{2pt}
\renewcommand{\arraystretch}{0.98}

\resizebox{\textwidth}{!}{%
\begin{tabular}{ll*{17}{r}}
\toprule
\textbf{Dataset} & \textbf{Metric}
& HA & ARI & L2P & COD & RAN & MEM & INF
& PAT & ITR & TIM & DCR & STG & AGC
& TRX & TFM & MOI & \textbf{TCL} \\
\midrule

\multirow{4}{*}{I94}
& MAE$\blacktriangledown$ & $0.41$ & $0.84$ & $0.44$ & $0.44$ & $0.42$ & $0.41$ & $0.39$ & $0.33$ & $0.34$ & $0.34$ & / & / & $0.39$ & $0.74$ & $0.57$ & $0.63$ & $\mathbf{0.30}$ \\
& MSE$\blacktriangledown$ & $0.32$ & $1.27$ & $0.25$ & $0.23$ & $0.22$ & $0.24$ & $0.33$ & $0.27$ & $0.28$ & $0.28$ & / & / & $0.29$ & $0.89$ & $0.54$ & $0.65$ & $\mathbf{0.20}$ \\
& Skill$\blacktriangle$ & $0.46$ & $-0.09$ & $0.48$ & $0.47$ & $0.53$ & $0.58$ & $0.49$ & $0.56$ & $0.55$ & $0.55$ & / & / & $0.38$ & $0.05$ & $0.27$ & $0.19$ & $\mathbf{0.61}$ \\
& BWT$\blacktriangle$ & / & / & $\mathbf{0.03}$ & $\mathbf{0.03}$ & $0.02$ & $0.02$ & $0.02$ & $0.02$ & $0.01$ & $0.01$ & / & / & $-0.05$ & / & / & / & $-0.03$ \\
\midrule

\multirow{4}{*}{MTA}
& MAE$\blacktriangledown$ & $0.23$ & $0.35$ & $0.23$ & $0.20$ & $0.19$ & $0.24$ & $0.19$ & $0.28$ & $0.26$ & $0.29$ & / & / & $0.31$ & $0.36$ & $0.38$ & $0.34$ & $\mathbf{0.18}$ \\
& MSE$\blacktriangledown$ & $0.20$ & $0.39$ & $0.21$ & $0.19$ & $0.24$ & $0.19$ & $0.28$ & $0.21$ & $0.19$ & $0.22$ & / & / & $0.23$ & $0.45$ & $0.51$ & $0.45$ & $\mathbf{0.16}$ \\
& Skill$\blacktriangle$ & $0.35$ & $-0.01$ & $0.39$ & $0.41$ & $0.46$ & $0.47$ & $0.43$ & $0.19$ & $0.24$ & $0.18$ & / & / & $0.37$ & $-0.04$ & $-0.08$ & $0.02$ & $\mathbf{0.48}$ \\
& BWT$\blacktriangle$ & / & / & $0.01$ & $0.01$ & $0.01$ & $\mathbf{0.02}$ & $0.01$ & $0.00$ & $0.01$ & $0.00$ & / & / & $0.00$ & / & / & / & $0.00$ \\
\midrule

\multirow{4}{*}{DCN}
& MAE$\blacktriangledown$ & $4.32$ & $0.35$ & $\mathbf{0.20}$ & $0.34$ & $0.34$ & $0.33$ & $\mathbf{0.20}$ & $0.38$ & $0.37$ & $0.40$ & $0.24$ & $0.39$ & $0.55$ & $1.53$ & $1.48$ & $\mathbf{0.20}$ & $1.72$ \\
& MSE$\blacktriangledown$ & $35.46$ & $0.32$ & $0.09$ & $0.30$ & $0.30$ & $0.29$ & $\mathbf{0.08}$ & $0.23$ & $0.21$ & $0.24$ & $0.11$ & $0.30$ & $0.60$ & $3.32$ & $3.15$ & $\mathbf{0.08}$ & $3.28$ \\
& Skill$\blacktriangle$ & $-10.46$ & $-0.07$ & $0.10$ & $-0.08$ & $-0.08$ & $-0.07$ & $0.09$ & $-0.76$ & $-0.68$ & $-0.83$ & $-0.29$ & $-1.09$ & $-0.60$ & $0.17$ & $0.20$ & $-0.10$ & $\mathbf{0.34}$ \\
& BWT$\blacktriangle$ & / & / & $\mathbf{0.02}$ & $-0.03$ & $-0.03$ & $0.00$ & $\mathbf{0.02}$ & $0.01$ & $0.02$ & $0.02$ & $-0.01$ & $0.00$ & $-0.12$ & / & / & / & $-0.41$ \\
\midrule

\multirow{4}{*}{CLB}
& MAE$\blacktriangledown$ & $0.63$ & $0.51$ & $0.47$ & $0.46$ & $0.50$ & $0.48$ & $0.50$ & $0.88$ & $1.04$ & $1.07$ & / & / & $1.04$ & $0.47$ & $0.59$ & $0.51$ & $\mathbf{0.45}$ \\
& MSE$\blacktriangledown$ & $4.14$ & $6.71$ & $1.20$ & $1.24$ & $1.25$ & $1.10$ & $1.35$ & $7.55$ & $11.30$ & $11.44$ & / & / & $6.61$ & $0.80$ & $\mathbf{0.77}$ & $0.87$ & $4.68$ \\
& Skill$\blacktriangle$ & $-0.45$ & $-0.06$ & $-0.11$ & $-0.10$ & $-0.06$ & $0.10$ & $-0.19$ & $-0.97$ & $-1.30$ & $-1.39$ & / & / & $-1.60$ & $0.44$ & $\mathbf{0.47}$ & $0.43$ & $0.13$ \\
& BWT$\blacktriangle$ & / & / & $-0.10$ & $-0.08$ & $-0.07$ & $-0.04$ & $-0.12$ & $0.03$ & $-0.01$ & $-0.02$ & / & / & $-0.54$ & / & / & / & $\mathbf{0.05}$ \\
\midrule

\multirow{4}{*}{CLP}
& MAE$\blacktriangledown$ & $0.62$ & $0.54$ & $0.49$ & $0.49$ & $0.49$ & $0.53$ & $0.47$ & $0.91$ & $0.94$ & $0.97$ & / & / & $0.84$ & $0.52$ & $0.56$ & $0.49$ & $\mathbf{0.46}$ \\
& MSE$\blacktriangledown$ & $2.91$ & $4.00$ & $2.12$ & $1.85$ & $1.75$ & $1.18$ & $1.95$ & $6.49$ & $6.60$ & $7.79$ & / & / & $5.04$ & $\mathbf{0.77}$ & $0.78$ & $\mathbf{0.77}$ & $2.73$ \\
& Skill$\blacktriangle$ & $-0.21$ & $-0.03$ & $0.03$ & $0.03$ & $0.03$ & $0.15$ & $0.06$ & $-0.77$ & $-0.83$ & $-0.89$ & / & / & $-0.72$ & $\mathbf{0.33}$ & $0.13$ & $0.07$ & $0.17$ \\
& BWT$\blacktriangle$ & / & / & $-0.07$ & $-0.07$ & $-0.08$ & $\mathbf{0.04}$ & $-0.06$ & $0.03$ & $0.03$ & $\mathbf{0.04}$ & / & / & $-0.35$ & / & / & / & $-0.04$ \\
\midrule

\multirow{4}{*}{PHZ}
& MAE$\blacktriangledown$ & $0.76$ & $0.33$ & $0.76$ & $0.75$ & $0.74$ & $0.84$ & $0.76$ & $0.51$ & $0.48$ & $0.51$ & $0.38$ & $0.68$ & $0.55$ & $0.33$ & $0.31$ & $0.30$ & $\mathbf{0.26}$ \\
& MSE$\blacktriangledown$ & $1.78$ & $0.28$ & $0.94$ & $0.92$ & $0.89$ & $1.13$ & $0.94$ & $0.56$ & $0.59$ & $0.56$ & $0.41$ & $1.66$ & $0.68$ & $0.40$ & $0.32$ & $0.28$ & $\mathbf{0.17}$ \\
& Skill$\blacktriangle$ & $-1.39$ & $-0.05$ & $-1.40$ & $-1.39$ & $-1.36$ & $-1.67$ & $-1.42$ & $-0.65$ & $-0.56$ & $-0.65$ & $-0.18$ & $-1.10$ & $-0.76$ & $-0.16$ & $-0.09$ & $-0.07$ & $\mathbf{0.18}$ \\
& BWT$\blacktriangle$ & / & / & $-0.20$ & $-0.20$ & $-0.20$ & $-0.22$ & $-0.21$ & $0.00$ & $0.00$ & $-0.01$ & $0.00$ & $-0.11$ & $-0.11$ & / & / & / & $\mathbf{0.03}$ \\
\midrule

\multirow{4}{*}{PSH}
& MAE$\blacktriangledown$ & $0.71$ & $0.28$ & $0.74$ & $0.75$ & $0.74$ & $0.97$ & $0.77$ & $0.61$ & $0.57$ & $0.62$ & $0.31$ & $0.42$ & $0.37$ & $0.25$ & $0.24$ & $0.25$ & $\mathbf{0.22}$ \\
& MSE$\blacktriangledown$ & $1.28$ & $0.33$ & $1.00$ & $1.01$ & $0.99$ & $1.73$ & $1.10$ & $0.82$ & $0.68$ & $0.81$ & $0.34$ & $0.54$ & $0.43$ & $0.37$ & $0.31$ & $0.28$ & $\mathbf{0.17}$ \\
& Skill$\blacktriangle$ & $-1.40$ & $0.01$ & $-1.56$ & $-1.61$ & $-1.55$ & $-2.34$ & $-1.67$ & $-1.17$ & $-1.00$ & $-1.19$ & $-0.09$ & $-0.52$ & $-0.32$ & $-0.08$ & $-0.06$ & $-0.08$ & $\mathbf{0.24}$ \\
& BWT$\blacktriangle$ & / & / & $-0.19$ & $-0.19$ & $-0.19$ & $-0.21$ & $-0.20$ & $-0.01$ & $0.00$ & $-0.01$ & $-0.05$ & $-0.05$ & $-0.02$ & / & / & / & $\mathbf{0.01}$ \\
\midrule

\multirow{4}{*}{MFL}
& MAE$\blacktriangledown$ & $0.69$ & $0.39$ & $0.87$ & $0.86$ & $0.82$ & $0.95$ & $0.84$ & $8.15$ & $7.76$ & $0.87$ & / & / & $0.57$ & $0.39$ & / & $0.32$ & $\mathbf{0.29}$ \\
& MSE$\blacktriangledown$ & $1.19$ & $0.64$ & $1.48$ & $1.47$ & $1.40$ & $2.00$ & $1.43$ & $3765.21$ & $3420.57$ & $2.49$ & / & / & $1.67$ & $0.99$ & / & $0.49$ & $\mathbf{0.35}$ \\
& Skill$\blacktriangle$ & $-0.77$ & $0.00$ & $-1.23$ & $-1.21$ & $-1.10$ & $-1.44$ & $-1.17$ & $-28.65$ & $-27.24$ & $-1.26$ & / & / & $-0.51$ & $-0.33$ & / & $-0.09$ & $\mathbf{0.03}$ \\
& BWT$\blacktriangle$ & / & / & $-0.30$ & $-0.29$ & $-0.26$ & $-0.24$ & $-0.28$ & $-0.04$ & $\mathbf{0.16}$ & $-0.03$ & / & / & $-0.15$ & / & / & / & $0.00$ \\

\bottomrule
\end{tabular}%
}
\end{table*}

\subsection{Overall Performance}
\label{sec:overall_performance}

Table~\ref{tab:overall_performance} compares TraffiCL with 16 baselines on eight traffic datasets, covering statistical, Transformer-based, continual learning, foundation, and graph forecasting models. TraffiCL is evaluated using five random seeds (42--46). Metrics are first averaged across tasks within each run, followed by the calculation of mean and standard deviation across seeds. Only the mean values are reported. The symbol ``/'' denotes unavailable or inapplicable results. DCRNN and STGCN are not evaluated on datasets lacking reliable spatial graph structures. BWT is not reported for HA, ARIMA, TiREx-2, TimesFM, and Moirai 2.0, as these methods do not undergo sequential parameter updates under our evaluation protocol.

\subsubsection{Comparison with Classical and Time-Series Forecasting Models}
\label{sec:forecasting_comparison}

We first compare TraffiCL with representative classical and time-series forecasting models. The classical baselines include Historical Average (HA) and ARIMA, while the time-series forecasting baselines include PatchTST, iTransformer, and Timer. These methods provide strong references for evaluating forecasting performance under different modeling paradigms, ranging from statistical estimation to modern deep temporal representation learning. Unlike TraffiCL, these forecasting models are trained under a conventional forecasting paradigm and do not explicitly account for the continual evolution of traffic distributions. This comparison therefore examines whether a forecasting model trained without continual adaptation can maintain reliable predictive performance when traffic data are presented as a temporally evolving stream.

Table~\ref{tab:overall_performance} shows dataset-dependent accuracy. TCL reports a normalized MAE of 0.30 on Minneapolis I-94 and 0.18 on MTA Subway, with positive Skill values of 0.61 and 0.48. On Caltrans Bicycle and Caltrans Pedestrian, TCL attains lower reported MAE than the listed time-series Transformers, while its MSE does not uniformly improve on all forecasting models. On DC Nova, TCL has positive Skill but a higher normalized MAE and MSE than several supplied baselines. These results distinguish improvement over persistence from superiority over every competing model.

\subsubsection{Comparison with Continual Learning Methods}
\label{sec:cl_comparison}

We further compare TraffiCL with representative continual learning methods, including L2P, CODA-Prompt, RanPAC, MEMO, and InfLoRA. These approaches represent different strategies for mitigating catastrophic forgetting, including prompt-based knowledge retrieval, compositional adaptation, feature-space expansion, and parameter-efficient low-rank updates. All methods follow the same chronological task stream and are evaluated under the same forecasting protocol. Unlike conventional continual learning methods that organize knowledge primarily according to task boundaries, TraffiCL organizes adaptive knowledge according to traffic domains and domain-specific traffic states. This distinction is particularly relevant to traffic forecasting because temporally separated tasks may exhibit similar traffic dynamics, while adjacent tasks may undergo substantial distributional changes. The hierarchical expert structure allocates new-task capacity according to representation similarity, while historical evaluation and replay restore recorded assignments as specified in Section~\ref{sec:routing}.

The TCL column reports positive normalized-MAE BWT on Caltrans Bicycle and PVCGN Hangzhou, at 0.05 and 0.03, respectively, but negative BWT on DC Nova and Caltrans Pedestrian, at $-0.41$ and $-0.04$. Near-zero values on MTA Subway and Shanghai MetroFlow indicate limited net change at the displayed precision. Thus, positive persistence Skill does not imply positive backward transfer. Forget is defined above for evaluation but is not displayed in this comparison table.

\subsubsection{Comparison with Spatio-Temporal Graph Models}
\label{sec:graph_comparison}

We additionally compare TraffiCL with representative spatio-temporal graph forecasting models, including DCRNN, STGCN, and AGCRN. Since these models require an explicit or reliably reconstructable graph structure, the comparison is restricted to datasets for which consistent spatial connectivity information is available. We therefore report graph-based results on DC Nova, PVCGN Hangzhou, and PVCGN Shanghai rather than artificially constructing graph structures for datasets without reliable topology information.

This comparison evaluates whether explicitly modeling spatial dependencies provides a consistent advantage over the representation-based continual forecasting strategy adopted by TraffiCL. While graph models encode structured spatial interactions directly, TraffiCL focuses on adapting reusable temporal forecasting knowledge under evolving traffic distributions without requiring a predefined graph.

In the supplied graph-model results, DC Nova remains challenging for TCL: its normalized MAE of 1.72 exceeds the DCRNN and STGCN values of 0.24 and 0.39. On PVCGN Shanghai and PVCGN Hangzhou, the reported TCL MAE values are 0.22 and 0.26. These comparisons illustrate that hierarchical continual adaptation does not uniformly replace the advantages of explicit graph modeling.

\section{ANALYSIS}
\label{sec:analysis}

We conduct additional analyses to better understand the behavior of TraffiCL under evolving traffic distributions. The reported analyses examine component ablations and sensitivity to replay memory size, adapter capacity, and knowledge-retention weights.

\subsection{Component Ablation}
\label{sec:ablation}

We conduct component ablation experiments to evaluate the contributions of the main architectural components of TraffiCL. Five variants are considered, namely removing the domain experts, state experts, domain routing, state routing, and EMA teacher, respectively. All variants are evaluated using the same datasets and continual learning protocol as the complete framework. We report MAE and MSE to examine how each component affects forecasting accuracy under evolving traffic distributions.

As shown in Table~\ref{tab:ablation}, the complete TraffiCL framework achieves the lowest MAE and MSE on Shanghai MetroFlow, PVCGN Shanghai, and PVCGN Hangzhou. The complete model also obtains the lowest MAE on MTA Subway and Caltrans Pedestrian. These results indicate that hierarchical domain--state adaptation, regime routing, and teacher-guided retention can jointly support accurate forecasting across heterogeneous traffic streams. In particular, the consistent performance on the two PVCGN datasets suggests that combining coarse-grained domain adaptation with fine-grained state adaptation is beneficial for modeling complex traffic variations.

Nevertheless, the effects of individual components are not uniform across datasets. On DC Nova, removing the domain expert reduces MAE from 1.72 to 0.86 and MSE from 3.28 to 0.94. Removing the EMA teacher also improves forecasting accuracy on Caltrans Bicycle and Minneapolis I-94. For Caltrans Pedestrian, the complete framework achieves a slightly lower MAE, whereas removing the EMA teacher yields a lower MSE. These observations suggest that the benefits of hierarchical adaptation and knowledge retention depend on the characteristics of the incoming traffic distributions. In some settings, additional adaptation or retention constraints may introduce interference that limits predictive accuracy.

Overall, the ablation results demonstrate dataset-dependent contributions of the proposed components rather than uniform improvements from every mechanism. Forecasting accuracy alone does not establish improved knowledge retention; the normalized-MAE BWT values in Table~\ref{tab:overall_performance} provide a separate view of historical-task performance.

\begin{table}[t]
\centering
\caption{Component configurations of the TraffiCL ablation variants. Check marks indicate retained components, while crosses indicate removed components.}
\label{tab:ablation_config}

\footnotesize
\setlength{\tabcolsep}{2pt}
\renewcommand{\arraystretch}{1.20}

\begin{tabular*}{\columnwidth}{@{\extracolsep{\fill}}lccccc@{}}
\toprule
\textbf{Variant}
& \shortstack{\textbf{Domain}\\\textbf{Expert}\\\textbf{(DE)}}
& \shortstack{\textbf{State}\\\textbf{Expert}\\\textbf{(SE)}}
& \shortstack{\textbf{Domain}\\\textbf{Routing}\\\textbf{(DR)}}
& \shortstack{\textbf{State}\\\textbf{Routing}\\\textbf{(SR)}}
& \shortstack{\textbf{EMA}\\\textbf{Teacher}} \\
\midrule

DE
& \ding{55} & \ding{51} & \ding{51} & \ding{51} & \ding{51} \\

SE
& \ding{51} & \ding{55} & \ding{51} & \ding{51} & \ding{51} \\

DR
& \ding{51} & \ding{51} & \ding{55} & \ding{51} & \ding{51} \\

SR
& \ding{51} & \ding{51} & \ding{51} & \ding{55} & \ding{51} \\

EMA
& \ding{51} & \ding{51} & \ding{51} & \ding{51} & \ding{55} \\

\midrule

\textbf{Full}
& \ding{51} & \ding{51} & \ding{51} & \ding{51} & \ding{51} \\

\bottomrule
\end{tabular*}

\end{table}

\begin{table}[t]
\centering
\caption{Ablation study of TraffiCL across eight datasets. Lower MAE and MSE indicate better performance. Best results are highlighted in bold.}
\label{tab:ablation}

\footnotesize
\setlength{\tabcolsep}{2pt}
\renewcommand{\arraystretch}{1.12}

\begin{tabular*}{\columnwidth}{@{\extracolsep{\fill}}llcccccc@{}}
\toprule
\textbf{Data} & \textbf{Metric}
& \textbf{DE} & \textbf{SE}
& \textbf{DR} & \textbf{SR}
& \textbf{EMA} & \textbf{Full} \\
\midrule

\multirow{2}{*}{MFL}
& MAE & $0.29$ & $0.29$ & $0.31$ & $0.29$ & $0.31$ & $\mathbf{0.28}$ \\
& MSE & $0.40$ & $0.38$ & $0.37$ & $0.35$ & $0.36$ & $\mathbf{0.35}$ \\
\addlinespace[2pt]

\multirow{2}{*}{PSH}
& MAE & $0.23$ & $0.23$ & $0.22$ & $0.22$ & $0.23$ & $\mathbf{0.22}$ \\
& MSE & $0.20$ & $0.19$ & $0.18$ & $0.18$ & $0.20$ & $\mathbf{0.17}$ \\
\addlinespace[2pt]

\multirow{2}{*}{PHZ}
& MAE & $0.27$ & $0.26$ & $0.26$ & $0.26$ & $0.28$ & $\mathbf{0.26}$ \\
& MSE & $0.20$ & $0.18$ & $0.18$ & $0.18$ & $0.21$ & $\mathbf{0.17}$ \\
\addlinespace[2pt]

\multirow{2}{*}{CLP}
& MAE & $0.48$ & $0.49$ & $0.50$ & $0.50$ & $0.46$ & $\mathbf{0.46}$ \\
& MSE & $2.84$ & $2.76$ & $3.17$ & $2.93$ & $\mathbf{2.61}$ & $2.73$ \\
\addlinespace[2pt]

\multirow{2}{*}{CLB}
& MAE & $0.49$ & $0.48$ & $0.47$ & $0.49$ & $\mathbf{0.44}$ & $0.45$ \\
& MSE & $5.24$ & $4.57$ & $4.67$ & $4.38$ & $\mathbf{4.11}$ & $4.68$ \\
\addlinespace[2pt]

\multirow{2}{*}{DCN}
& MAE & $\mathbf{0.86}$ & $1.95$ & $1.85$ & $1.08$ & $1.55$ & $1.72$ \\
& MSE & $\mathbf{0.94}$ & $4.11$ & $3.92$ & $1.41$ & $2.67$ & $3.28$ \\
\addlinespace[2pt]

\multirow{2}{*}{MTA}
& MAE & $0.21$ & $0.19$ & $0.20$ & $0.21$ & $0.25$ & $\mathbf{0.18}$ \\
& MSE & $0.20$ & $0.17$ & $0.19$ & $0.21$ & $0.16$ & $\mathbf{0.16}$ \\
\addlinespace[2pt]

\multirow{2}{*}{I94}
& MAE & $0.65$ & $0.38$ & $0.31$ & $0.36$ & $\mathbf{0.29}$ & $0.30$ \\
& MSE & $0.91$ & $0.38$ & $0.28$ & $0.39$ & $\mathbf{0.19}$ & $0.20$ \\

\bottomrule
\end{tabular*}

\end{table}


\subsection{Hyperparameter Sensitivity}
\label{sec:hyperparameter_sensitivity}

We investigate the sensitivity of TraffiCL to four key hyperparameters: replay memory size, expert bottleneck dimension, replay loss weight, and distillation loss weight. These parameters respectively control historical sample retention, adaptive expert capacity, and the relative contributions of replay and teacher-guided knowledge preservation during continual adaptation. To isolate their effects, we vary one hyperparameter at a time while keeping the remaining settings fixed. The default configurations are a memory size of 64, a bottleneck dimension of 16, a replay weight of 0.5, and a distillation weight of 0.1. We examine the resulting forecasting performance across eight traffic datasets using normalized MAE scores, where lower prediction errors correspond to larger radar radii.


\begin{figure}[t]
    \centering
    \IfFileExists{figure/Fig4.pdf}{%
        \includegraphics[width=\columnwidth]{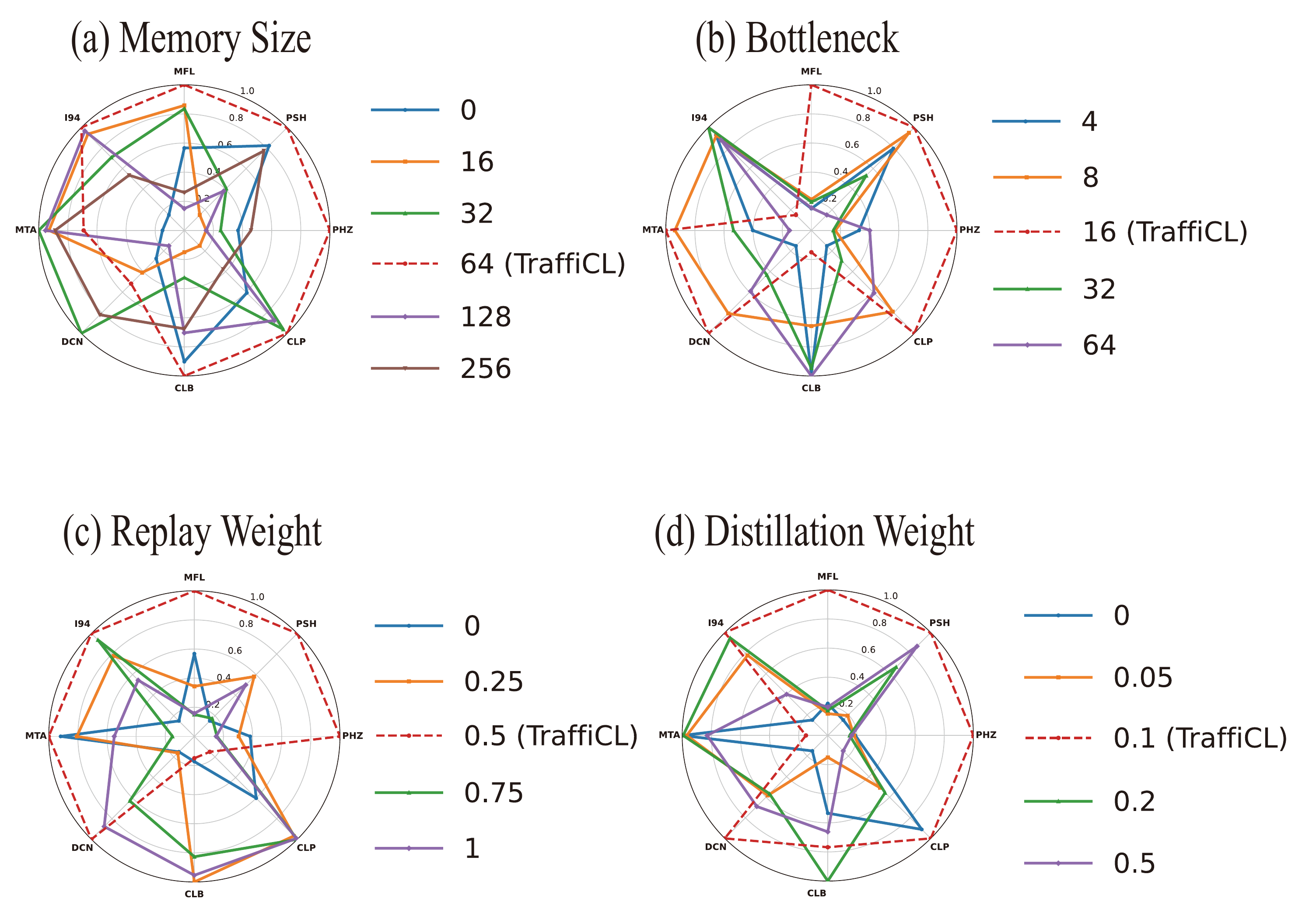}%
    }{\fbox{\parbox[c][40mm][c]{.88\columnwidth}{\centering Missing sensitivity figure\\Upload \texttt{figure/Fig4.pdf}}}}
    \caption{Hyperparameter sensitivity analysis of TraffiCL across eight traffic datasets. The four panels illustrate the effects of (a) replay memory size, (b) expert bottleneck dimension, (c) replay loss weight, and (d) distillation loss weight. Each colored curve represents a different parameter configuration, while the red dashed curve denotes the default TraffiCL configuration. Larger normalized scores indicate lower MAE.}
    \Description{Four radar plots showing the sensitivity of TraffiCL to different hyperparameter configurations across eight traffic datasets.}
    \label{fig:hyperparameter_sensitivity}
\end{figure}


\paragraph{\textbf{Memory Size.}}

As illustrated in Fig.~\ref{fig:hyperparameter_sensitivity}(a), the replay memory size substantially influences forecasting performance across heterogeneous traffic datasets. The default memory size of 64 achieves the lowest MAE on six of the eight datasets, including Shanghai MetroFlow, PVCGN Shanghai, PVCGN Hangzhou, Caltrans Pedestrian, Caltrans Bicycle, and Minneapolis I-94. In particular, the default configuration exhibits a clear advantage on Shanghai MetroFlow and the two PVCGN datasets, indicating that retaining an appropriate amount of historical information can support continual forecasting under evolving traffic distributions.

However, increasing the memory size does not consistently improve forecasting accuracy. DC Nova and MTA Subway achieve their lowest MAE with a memory size of 32, while larger memory configurations generally fail to provide further improvements. These observations suggest that historical replay capacity must be balanced against adaptation to newly arriving traffic patterns. Consequently, a memory size of 64 is adopted as a shared configuration across the evaluated datasets rather than an individually optimized setting for every traffic stream.


\paragraph{\textbf{Bottleneck.}}

Figure~\ref{fig:hyperparameter_sensitivity}(b) examines the influence of the expert bottleneck dimension, which determines the representational capacity of the domain and state adapters. The default dimension of 16 achieves the lowest MAE on six datasets, including Shanghai MetroFlow, PVCGN Shanghai, PVCGN Hangzhou, Caltrans Pedestrian, DC Nova, and MTA Subway. This observation indicates that moderate expert capacity can effectively capture distribution-specific traffic variations without requiring excessively large adaptive modules.

Nevertheless, the optimal bottleneck dimension varies across datasets. Caltrans Bicycle achieves its lowest MAE with a dimension of 64, whereas Minneapolis I-94 favors a dimension of 32. Furthermore, increasing the bottleneck dimension beyond 16 produces higher forecasting errors on several datasets. These results demonstrate that greater representational capacity does not necessarily improve forecasting accuracy and that the effectiveness of adaptive experts depends on the characteristics and complexity of the underlying traffic distributions.


\paragraph{\textbf{Replay Weight.}}

Figure~\ref{fig:hyperparameter_sensitivity}(c) presents the sensitivity to the replay loss weight, which controls the contribution of historical samples during continual model updates. The default replay weight of 0.5 achieves the lowest MAE on six datasets, including Shanghai MetroFlow, PVCGN Shanghai, PVCGN Hangzhou, DC Nova, MTA Subway, and Minneapolis I-94. These results suggest that incorporating historical information with an appropriate weighting can support forecasting accuracy across multiple continual traffic streams.

However, the influence of replay regularization is not uniform. Caltrans Pedestrian achieves its lowest MAE with a replay weight of 0.75, whereas Caltrans Bicycle favors a lower weight of 0.25. These differences indicate that the relative importance of historical replay varies with the characteristics of the incoming data. An excessively large replay weight may restrict adaptation to new traffic patterns, while an insufficient weight may reduce the influence of previously observed information. The default value of 0.5 therefore provides a common experimental setting rather than a universally optimal replay strength.


\paragraph{\textbf{Distillation Weight.}}

Figure~\ref{fig:hyperparameter_sensitivity}(d) investigates the effect of the knowledge distillation weight, which determines the contribution of teacher-guided retention during continual adaptation. The default weight of 0.1 achieves the lowest MAE on six datasets, including Shanghai MetroFlow, PVCGN Shanghai, PVCGN Hangzhou, Caltrans Pedestrian, DC Nova, and Minneapolis I-94. This result suggests that a moderate distillation constraint can be compatible with accurate forecasting across traffic streams exhibiting heterogeneous spatial and temporal characteristics.

Nevertheless, Caltrans Bicycle and MTA Subway exhibit different preferences. Caltrans Bicycle achieves its lowest MAE with a distillation weight of 0.2, while MTA Subway obtains its lowest MAE when distillation is disabled. These observations indicate that the strength of teacher-guided retention has a dataset-dependent influence on forecasting accuracy. Although distillation is intended to preserve historical predictive behavior, its contribution must be balanced against the flexibility required to adapt to newly observed traffic distributions.


Overall, the sensitivity results demonstrate that both adaptive expert capacity and knowledge-retention strength influence the forecasting performance of TraffiCL. The default configuration achieves favorable results across multiple datasets, particularly Shanghai MetroFlow and the two PVCGN datasets, while alternative settings provide improvements in several specific cases. These findings highlight the heterogeneous responses of continual traffic streams to hyperparameter choices and indicate that no single configuration is uniformly optimal across all datasets. These accuracy trends should be interpreted separately from the backward-transfer results in Table~\ref{tab:overall_performance}.

\section{CONCLUSION}
\label{sec:conclusion}

In this paper, we presented \textbf{TraffiCL}, a regime-aware continual learning framework for forecasting over evolving spatio-temporal traffic data streams. Unlike conventional approaches that primarily associate adaptive knowledge with chronological tasks, TraffiCL organizes historical knowledge according to recurring traffic distributions. Specifically, a shared Cross-Node Transformer extracts transferable traffic representations, while hierarchical domain--state routing identifies global traffic regimes and local operating states through prototype similarity. Capacity-bounded adaptive experts enable selective knowledge reuse and distribution-specific adaptation without unrestricted model expansion. Furthermore, task-balanced replay and teacher-guided knowledge retention help preserve historical forecasting capabilities during sequential learning.

We evaluated TraffiCL on eight heterogeneous real-world traffic datasets against 16 baseline methods using five random seeds (42--46), reporting mean performance across runs. The experimental results demonstrate the effectiveness of the proposed framework in continual traffic forecasting, while also revealing differences in forecasting performance across datasets. Component ablation experiments examine the contributions of individual modules, and hyperparameter sensitivity analyses investigate the effects of memory capacity, expert configuration, and retention-related parameters. The results also highlight that improvements in forecasting accuracy do not necessarily correspond to uniformly reduced forgetting, reflecting the challenges of balancing historical knowledge retention and adaptation to evolving distributions. Future work will investigate more efficient knowledge organization and expert allocation, as well as the scalability of continual forecasting over longer and more diverse spatio-temporal data streams.

\bibliographystyle{ACM-Reference-Format}
\bibliography{references}


\begin{thebibliography}{41}


\ifx \showCODEN    \undefined \def \showCODEN     #1{\unskip}     \fi
\ifx \showDOI      \undefined \def \showDOI       #1{#1}\fi
\ifx \showISBNx    \undefined \def \showISBNx     #1{\unskip}     \fi
\ifx \showISBNxiii \undefined \def \showISBNxiii  #1{\unskip}     \fi
\ifx \showISSN     \undefined \def \showISSN      #1{\unskip}     \fi
\ifx \showLCCN     \undefined \def \showLCCN      #1{\unskip}     \fi
\ifx \shownote     \undefined \def \shownote      #1{#1}          \fi
\ifx \showarticletitle \undefined \def \showarticletitle #1{#1}   \fi
\ifx \showURL      \undefined \def \showURL       {\relax}        \fi
\providecommand\bibfield[2]{#2}
\providecommand\bibinfo[2]{#2}
\providecommand\natexlab[1]{#1}
\providecommand\showeprint[2][]{arXiv:#2}

\bibitem[\protect\citeauthoryear{Bai, Yao, Li, Wang, and Wang}{Bai et~al\mbox{.}}{2020}]%
        {bai2020agcrn}
\bibfield{author}{\bibinfo{person}{Lei Bai}, \bibinfo{person}{Lina Yao}, \bibinfo{person}{Can Li}, \bibinfo{person}{Xianzhi Wang}, {and} \bibinfo{person}{Can Wang}.} \bibinfo{year}{2020}\natexlab{}.
\newblock \showarticletitle{Adaptive Graph Convolutional Recurrent Network for Traffic Forecasting}. In \bibinfo{booktitle}{\emph{Advances in Neural Information Processing Systems}}, Vol.~\bibinfo{volume}{33}. \bibinfo{pages}{17804--17815}.
\newblock
\urldef\tempurl%
\url{https://proceedings.neurips.cc/paper_files/paper/2020/hash/ce1aad92b939420fc17005e5461e6f48-Abstract.html}
\showURL{%
\tempurl}


\bibitem[\protect\citeauthoryear{Buzzega, Boschini, Porrello, Abati, and Calderara}{Buzzega et~al\mbox{.}}{2020}]%
        {buzzega2020dark}
\bibfield{author}{\bibinfo{person}{Pietro Buzzega}, \bibinfo{person}{Matteo Boschini}, \bibinfo{person}{Angelo Porrello}, \bibinfo{person}{Davide Abati}, {and} \bibinfo{person}{Simone Calderara}.} \bibinfo{year}{2020}\natexlab{}.
\newblock \showarticletitle{Dark Experience for General Continual Learning: A Strong, Simple Baseline}. In \bibinfo{booktitle}{\emph{Advances in Neural Information Processing Systems}}, Vol.~\bibinfo{volume}{33}. \bibinfo{pages}{15920--15930}.
\newblock


\bibitem[\protect\citeauthoryear{{California Department of Transportation}}{{California Department of Transportation}}{2025}]%
        {caltrans_bicycle}
\bibfield{author}{\bibinfo{person}{{California Department of Transportation}}.} \bibinfo{year}{2025}\natexlab{}.
\newblock \bibinfo{title}{{Active Transportation Count Dataset}}.
\newblock \bibinfo{howpublished}{California Open Data Portal}.
\newblock
\urldef\tempurl%
\url{https://publish.data.ca.gov/dataset/at-count-dataset}
\showURL{%
\tempurl}
\newblock
\shownote{Includes Bicycle Count Dataset 2023 and Pedestrian Count Dataset 2023.}


\bibitem[\protect\citeauthoryear{Chen and Liang}{Chen and Liang}{2025}]%
        {chen2025eac}
\bibfield{author}{\bibinfo{person}{Wei Chen} {and} \bibinfo{person}{Yuxuan Liang}.} \bibinfo{year}{2025}\natexlab{}.
\newblock \showarticletitle{Expand and Compress: Exploring Tuning Principles for Continual Spatio-Temporal Graph Forecasting}. In \bibinfo{booktitle}{\emph{International Conference on Learning Representations}}.
\newblock


\bibitem[\protect\citeauthoryear{Chen, Wang, and Xie}{Chen et~al\mbox{.}}{2021}]%
        {chen2021trafficstream}
\bibfield{author}{\bibinfo{person}{Xu Chen}, \bibinfo{person}{Junshan Wang}, {and} \bibinfo{person}{Kunqing Xie}.} \bibinfo{year}{2021}\natexlab{}.
\newblock \showarticletitle{{TrafficStream}: A Streaming Traffic Flow Forecasting Framework Based on Graph Neural Networks and Continual Learning}. In \bibinfo{booktitle}{\emph{Proceedings of the Thirtieth International Joint Conference on Artificial Intelligence}}. \bibinfo{publisher}{International Joint Conferences on Artificial Intelligence Organization}, \bibinfo{pages}{3620--3626}.
\newblock
\urldef\tempurl%
\url{https://doi.org/10.24963/ijcai.2021/498}
\showDOI{\tempurl}


\bibitem[\protect\citeauthoryear{Das, Kong, Sen, and Zhou}{Das et~al\mbox{.}}{2024}]%
        {Timesfm}
\bibfield{author}{\bibinfo{person}{Abhimanyu Das}, \bibinfo{person}{Weihao Kong}, \bibinfo{person}{Rajat Sen}, {and} \bibinfo{person}{Yichen Zhou}.} \bibinfo{year}{2024}\natexlab{}.
\newblock \showarticletitle{A Decoder-Only Foundation Model for Time-Series Forecasting}. In \bibinfo{booktitle}{\emph{Proceedings of the 41st International Conference on Machine Learning}} \emph{(\bibinfo{series}{Proceedings of Machine Learning Research})}, Vol.~\bibinfo{volume}{235}. \bibinfo{publisher}{PMLR}, \bibinfo{pages}{10148--10167}.
\newblock
\urldef\tempurl%
\url{https://proceedings.mlr.press/v235/das24c.html}
\showURL{%
\tempurl}


\bibitem[\protect\citeauthoryear{Han, Zhang, Liu, Tao, Tan, and Xiong}{Han et~al\mbox{.}}{2024}]%
        {han2024bigst}
\bibfield{author}{\bibinfo{person}{Jindong Han}, \bibinfo{person}{Weijia Zhang}, \bibinfo{person}{Hao Liu}, \bibinfo{person}{Tao Tao}, \bibinfo{person}{Naiqiang Tan}, {and} \bibinfo{person}{Hui Xiong}.} \bibinfo{year}{2024}\natexlab{}.
\newblock \showarticletitle{{BigST}: Linear Complexity Spatio-Temporal Graph Neural Network for Traffic Forecasting on Large-Scale Road Networks}.
\newblock \bibinfo{journal}{\emph{Proceedings of the VLDB Endowment}} \bibinfo{volume}{17}, \bibinfo{number}{5} (\bibinfo{year}{2024}), \bibinfo{pages}{1081--1090}.
\newblock
\urldef\tempurl%
\url{https://doi.org/10.14778/3641204.3641217}
\showDOI{\tempurl}


\bibitem[\protect\citeauthoryear{Hogue}{Hogue}{2019}]%
        {minneapolis_i94}
\bibfield{author}{\bibinfo{person}{J. Hogue}.} \bibinfo{year}{2019}\natexlab{}.
\newblock \bibinfo{title}{Metro Interstate Traffic Volume}.
\newblock \bibinfo{howpublished}{UCI Machine Learning Repository}.
\newblock
\urldef\tempurl%
\url{https://doi.org/10.24432/C5X60B}
\showDOI{\tempurl}
\newblock
\shownote{Dataset.}


\bibitem[\protect\citeauthoryear{Jiang and Luo}{Jiang and Luo}{2022}]%
        {jiang2022gnntraffic}
\bibfield{author}{\bibinfo{person}{Weiwei Jiang} {and} \bibinfo{person}{Jiayun Luo}.} \bibinfo{year}{2022}\natexlab{}.
\newblock \showarticletitle{Graph Neural Network for Traffic Forecasting: A Survey}.
\newblock \bibinfo{journal}{\emph{Expert Systems with Applications}}  \bibinfo{volume}{207} (\bibinfo{year}{2022}), \bibinfo{pages}{117921}.
\newblock
\urldef\tempurl%
\url{https://doi.org/10.1016/j.eswa.2022.117921}
\showDOI{\tempurl}


\bibitem[\protect\citeauthoryear{Kieu, Kieu, Han, Yang, Jensen, and Le}{Kieu et~al\mbox{.}}{2024}]%
        {kieu2024team}
\bibfield{author}{\bibinfo{person}{Duc Kieu}, \bibinfo{person}{Tung Kieu}, \bibinfo{person}{Peng Han}, \bibinfo{person}{Bin Yang}, \bibinfo{person}{Christian~S. Jensen}, {and} \bibinfo{person}{Bac Le}.} \bibinfo{year}{2024}\natexlab{}.
\newblock \showarticletitle{{TEAM}: Topological Evolution-aware Framework for Traffic Forecasting}.
\newblock \bibinfo{journal}{\emph{Proceedings of the VLDB Endowment}} \bibinfo{volume}{18}, \bibinfo{number}{2} (\bibinfo{year}{2024}), \bibinfo{pages}{265--278}.
\newblock
\urldef\tempurl%
\url{https://doi.org/10.14778/3705829.3705844}
\showDOI{\tempurl}


\bibitem[\protect\citeauthoryear{Kirkpatrick et~al\mbox{.}}{Kirkpatrick et~al\mbox{.}}{2017}]%
        {kirkpatrick2017ewc}
\bibfield{author}{\bibinfo{person}{James Kirkpatrick} {et~al\mbox{.}}} \bibinfo{year}{2017}\natexlab{}.
\newblock \showarticletitle{Overcoming Catastrophic Forgetting in Neural Networks}.
\newblock \bibinfo{journal}{\emph{Proceedings of the National Academy of Sciences}} \bibinfo{volume}{114}, \bibinfo{number}{13} (\bibinfo{year}{2017}), \bibinfo{pages}{3521--3526}.
\newblock


\bibitem[\protect\citeauthoryear{Li, Yu, Shahabi, and Liu}{Li et~al\mbox{.}}{2018}]%
        {li2018dcrnn}
\bibfield{author}{\bibinfo{person}{Yaguang Li}, \bibinfo{person}{Rose Yu}, \bibinfo{person}{Cyrus Shahabi}, {and} \bibinfo{person}{Yan Liu}.} \bibinfo{year}{2018}\natexlab{}.
\newblock \showarticletitle{Diffusion Convolutional Recurrent Neural Network: Data-Driven Traffic Forecasting}. In \bibinfo{booktitle}{\emph{International Conference on Learning Representations}}.
\newblock
\urldef\tempurl%
\url{https://research.google/pubs/diffusion-convolutional-recurrent-neural-network-data-driven-traffic-forecasting/}
\showURL{%
\tempurl}


\bibitem[\protect\citeauthoryear{Liang and Li}{Liang and Li}{2024}]%
        {liang2024inflora}
\bibfield{author}{\bibinfo{person}{Yan-Shuo Liang} {and} \bibinfo{person}{Wu-Jun Li}.} \bibinfo{year}{2024}\natexlab{}.
\newblock \showarticletitle{{InfLoRA}: Interference-Free Low-Rank Adaptation for Continual Learning}. In \bibinfo{booktitle}{\emph{Proceedings of the IEEE/CVF Conference on Computer Vision and Pattern Recognition}}. \bibinfo{publisher}{IEEE}, \bibinfo{pages}{23638--23647}.
\newblock
\urldef\tempurl%
\url{https://openaccess.thecvf.com/content/CVPR2024/html/Liang_InfLoRA_Interference-Free_Low-Rank_Adaptation_for_Continual_Learning_CVPR_2024_paper.html}
\showURL{%
\tempurl}


\bibitem[\protect\citeauthoryear{Liu, Aksu, Liu, Liu, Yan, Pham, Sahoo, Xiong, Savarese, and Li}{Liu et~al\mbox{.}}{2025}]%
        {liu2026moirai2}
\bibfield{author}{\bibinfo{person}{Chenghao Liu}, \bibinfo{person}{Taha Aksu}, \bibinfo{person}{Juncheng Liu}, \bibinfo{person}{Xu Liu}, \bibinfo{person}{Hanshu Yan}, \bibinfo{person}{Quang Pham}, \bibinfo{person}{Doyen Sahoo}, \bibinfo{person}{Caiming Xiong}, \bibinfo{person}{Silvio Savarese}, {and} \bibinfo{person}{Junnan Li}.} \bibinfo{year}{2025}\natexlab{}.
\newblock \bibinfo{title}{{Moirai 2.0}: When Less Is More for Time Series Forecasting}.
\newblock \bibinfo{howpublished}{arXiv preprint arXiv:2511.11698}.
\newblock
\showeprint[arxiv]{2511.11698}~[cs.LG]
\urldef\tempurl%
\url{https://arxiv.org/abs/2511.11698}
\showURL{%
\tempurl}


\bibitem[\protect\citeauthoryear{Liu, Chen, Wu, Zhen, Li, and Lin}{Liu et~al\mbox{.}}{2022}]%
        {pvcgn_hangzhou}
\bibfield{author}{\bibinfo{person}{Lingbo Liu}, \bibinfo{person}{Jingwen Chen}, \bibinfo{person}{Hefeng Wu}, \bibinfo{person}{Jiajie Zhen}, \bibinfo{person}{Guanbin Li}, {and} \bibinfo{person}{Liang Lin}.} \bibinfo{year}{2022}\natexlab{}.
\newblock \showarticletitle{Physical-Virtual Collaboration Modeling for Intra- and Inter-Station Metro Ridership Prediction}.
\newblock \bibinfo{journal}{\emph{IEEE Transactions on Intelligent Transportation Systems}} \bibinfo{volume}{23}, \bibinfo{number}{4} (\bibinfo{year}{2022}), \bibinfo{pages}{3377--3391}.
\newblock
\urldef\tempurl%
\url{https://doi.org/10.1109/TITS.2020.3036057}
\showDOI{\tempurl}


\bibitem[\protect\citeauthoryear{Liu, Hu, Zhang, Wu, Wang, Ma, and Long}{Liu et~al\mbox{.}}{2024a}]%
        {liu2024itransformer}
\bibfield{author}{\bibinfo{person}{Yong Liu}, \bibinfo{person}{Tengge Hu}, \bibinfo{person}{Haoran Zhang}, \bibinfo{person}{Haixu Wu}, \bibinfo{person}{Shiyu Wang}, \bibinfo{person}{Lintao Ma}, {and} \bibinfo{person}{Mingsheng Long}.} \bibinfo{year}{2024}\natexlab{a}.
\newblock \showarticletitle{{iTransformer}: Inverted Transformers Are Effective for Time Series Forecasting}. In \bibinfo{booktitle}{\emph{International Conference on Learning Representations}}.
\newblock


\bibitem[\protect\citeauthoryear{Liu, Zhang, Li, Huang, Wang, and Long}{Liu et~al\mbox{.}}{2024b}]%
        {liu2024timer}
\bibfield{author}{\bibinfo{person}{Yong Liu}, \bibinfo{person}{Haoran Zhang}, \bibinfo{person}{Chenyu Li}, \bibinfo{person}{Xiangdong Huang}, \bibinfo{person}{Jianmin Wang}, {and} \bibinfo{person}{Mingsheng Long}.} \bibinfo{year}{2024}\natexlab{b}.
\newblock \showarticletitle{{Timer}: Generative Pre-trained Transformers Are Large Time Series Models}. In \bibinfo{booktitle}{\emph{Proceedings of the 41st International Conference on Machine Learning}} \emph{(\bibinfo{series}{Proceedings of Machine Learning Research})}, Vol.~\bibinfo{volume}{235}. \bibinfo{publisher}{PMLR}, \bibinfo{pages}{32369--32399}.
\newblock
\urldef\tempurl%
\url{https://proceedings.mlr.press/v235/liu24cb.html}
\showURL{%
\tempurl}


\bibitem[\protect\citeauthoryear{Lopez-Paz and Ranzato}{Lopez-Paz and Ranzato}{2017}]%
        {lopez2017gem}
\bibfield{author}{\bibinfo{person}{David Lopez-Paz} {and} \bibinfo{person}{Marc'Aurelio Ranzato}.} \bibinfo{year}{2017}\natexlab{}.
\newblock \showarticletitle{Gradient Episodic Memory for Continual Learning}. In \bibinfo{booktitle}{\emph{Advances in Neural Information Processing Systems}}, Vol.~\bibinfo{volume}{30}.
\newblock


\bibitem[\protect\citeauthoryear{Mao, Liu, Zheng, Wu, and Chen}{Mao et~al\mbox{.}}{2026}]%
        {mao2026pacp}
\bibfield{author}{\bibinfo{person}{Chenxin Mao}, \bibinfo{person}{Haibo Liu}, \bibinfo{person}{Zhenzhe Zheng}, \bibinfo{person}{Fan Wu}, {and} \bibinfo{person}{Guihai Chen}.} \bibinfo{year}{2026}\natexlab{}.
\newblock \showarticletitle{Smaller but Better: Plasticity-Preserving Continual Learning for Embedded AI}. In \bibinfo{booktitle}{\emph{Proceedings of the ACM Web Conference 2026}}.
\newblock
\urldef\tempurl%
\url{https://doi.org/10.1145/3774904.3792073}
\showDOI{\tempurl}


\bibitem[\protect\citeauthoryear{McDonnell, Gong, Parvaneh, Abbasnejad, and van~den Hengel}{McDonnell et~al\mbox{.}}{2023}]%
        {mcdonnell2023ranpac}
\bibfield{author}{\bibinfo{person}{Mark~D. McDonnell}, \bibinfo{person}{Dong Gong}, \bibinfo{person}{Amin Parvaneh}, \bibinfo{person}{Ehsan Abbasnejad}, {and} \bibinfo{person}{Anton van~den Hengel}.} \bibinfo{year}{2023}\natexlab{}.
\newblock \showarticletitle{{RanPAC}: Random Projections and Pre-trained Models for Continual Learning}. In \bibinfo{booktitle}{\emph{Advances in Neural Information Processing Systems}}, Vol.~\bibinfo{volume}{36}.
\newblock
\urldef\tempurl%
\url{https://proceedings.neurips.cc/paper_files/paper/2023/hash/2793dc35e14003dd367684d93d236847-Abstract-Conference.html}
\showURL{%
\tempurl}


\bibitem[\protect\citeauthoryear{{Metropolitan Transportation Authority}}{{Metropolitan Transportation Authority}}{2026a}]%
        {mta_subway}
\bibfield{author}{\bibinfo{person}{{Metropolitan Transportation Authority}}.} \bibinfo{year}{2026}\natexlab{a}.
\newblock \bibinfo{title}{{MTA Subway Hourly Ridership: 2020--2024}}.
\newblock \bibinfo{howpublished}{New York State Open Data}.
\newblock
\urldef\tempurl%
\url{https://data.ny.gov/d/wujg-7c2s}
\showURL{%
\tempurl}
\newblock
\shownote{Official dataset, last updated in 2026.}


\bibitem[\protect\citeauthoryear{{Metropolitan Transportation Authority}}{{Metropolitan Transportation Authority}}{2026b}]%
        {mta_subway_2025}
\bibfield{author}{\bibinfo{person}{{Metropolitan Transportation Authority}}.} \bibinfo{year}{2026}\natexlab{b}.
\newblock \bibinfo{title}{{MTA Subway Hourly Ridership: Beginning 2025}}.
\newblock \bibinfo{howpublished}{New York State Open Data}.
\newblock
\urldef\tempurl%
\url{https://data.ny.gov/d/5wq4-mkjj}
\showURL{%
\tempurl}
\newblock
\shownote{Official dataset, updated in 2026.}


\bibitem[\protect\citeauthoryear{Nie, Nguyen, Sinthong, and Kalagnanam}{Nie et~al\mbox{.}}{2023}]%
        {nie2023patchtst}
\bibfield{author}{\bibinfo{person}{Yuqi Nie}, \bibinfo{person}{Nam~H. Nguyen}, \bibinfo{person}{Phanwadee Sinthong}, {and} \bibinfo{person}{Jayant Kalagnanam}.} \bibinfo{year}{2023}\natexlab{}.
\newblock \showarticletitle{A Time Series Is Worth 64 Words: Long-Term Forecasting with Transformers}. In \bibinfo{booktitle}{\emph{International Conference on Learning Representations}}.
\newblock
\urldef\tempurl%
\url{https://openreview.net/forum?id=Jbdc0vTOcol}
\showURL{%
\tempurl}


\bibitem[\protect\citeauthoryear{Pham, Liu, Sahoo, and Hoi}{Pham et~al\mbox{.}}{2023}]%
        {pham2023fsnet}
\bibfield{author}{\bibinfo{person}{Quang Pham}, \bibinfo{person}{Chenghao Liu}, \bibinfo{person}{Doyen Sahoo}, {and} \bibinfo{person}{Steven C.~H. Hoi}.} \bibinfo{year}{2023}\natexlab{}.
\newblock \showarticletitle{Learning Fast and Slow for Online Time Series Forecasting}. In \bibinfo{booktitle}{\emph{International Conference on Learning Representations}}.
\newblock
\urldef\tempurl%
\url{https://openreview.net/forum?id=q-PbpHD3EOk}
\showURL{%
\tempurl}


\bibitem[\protect\citeauthoryear{Podest, Pichler, B{\"u}rger, Z{\'o}lyomi, Voggenberger, Berghammer, Klotz, B{\"o}ck, Klambauer, and Hochreiter}{Podest et~al\mbox{.}}{2026}]%
        {podest2026tirex2}
\bibfield{author}{\bibinfo{person}{Patrick Podest}, \bibinfo{person}{Marco Pichler}, \bibinfo{person}{Elias B{\"u}rger}, \bibinfo{person}{Levente Z{\'o}lyomi}, \bibinfo{person}{Bernhard Voggenberger}, \bibinfo{person}{Wilhelm Berghammer}, \bibinfo{person}{Daniel Klotz}, \bibinfo{person}{Sebastian B{\"o}ck}, \bibinfo{person}{G{\"u}nter Klambauer}, {and} \bibinfo{person}{Sepp Hochreiter}.} \bibinfo{year}{2026}\natexlab{}.
\newblock \bibinfo{title}{{TiRex-2}: Generalizing {TiRex} to Multivariate Data and Streaming}.
\newblock \bibinfo{howpublished}{Accepted at Advances in Neural Information Processing Systems (NeurIPS 2026)}.
\newblock
\showeprint[arxiv]{2607.01204}
\urldef\tempurl%
\url{https://nx-ai.github.io/tirex-2/}
\showURL{%
\tempurl}
\newblock
\shownote{Oral presentation; final proceedings metadata pending.}


\bibitem[\protect\citeauthoryear{Shao, Zhang, Wei, Wang, Xu, Cao, and Jensen}{Shao et~al\mbox{.}}{2022}]%
        {shao2022d2stgnn}
\bibfield{author}{\bibinfo{person}{Zezhi Shao}, \bibinfo{person}{Zhao Zhang}, \bibinfo{person}{Wei Wei}, \bibinfo{person}{Fei Wang}, \bibinfo{person}{Yongjun Xu}, \bibinfo{person}{Xin Cao}, {and} \bibinfo{person}{Christian~S. Jensen}.} \bibinfo{year}{2022}\natexlab{}.
\newblock \showarticletitle{Decoupled Dynamic Spatial-Temporal Graph Neural Network for Traffic Forecasting}.
\newblock \bibinfo{journal}{\emph{Proceedings of the VLDB Endowment}} \bibinfo{volume}{15}, \bibinfo{number}{11} (\bibinfo{year}{2022}), \bibinfo{pages}{2733--2746}.
\newblock
\urldef\tempurl%
\url{https://doi.org/10.14778/3551793.3551827}
\showDOI{\tempurl}


\bibitem[\protect\citeauthoryear{Smith, Karlinsky, Gutta, Cascante-Bonilla, Kim, Arbelle, Panda, Feris, and Kira}{Smith et~al\mbox{.}}{2023}]%
        {smith2023coda}
\bibfield{author}{\bibinfo{person}{James~Seale Smith}, \bibinfo{person}{Leonid Karlinsky}, \bibinfo{person}{Vyshnavi Gutta}, \bibinfo{person}{Paola Cascante-Bonilla}, \bibinfo{person}{Donghyun Kim}, \bibinfo{person}{Assaf Arbelle}, \bibinfo{person}{Rameswar Panda}, \bibinfo{person}{Rogerio Feris}, {and} \bibinfo{person}{Zsolt Kira}.} \bibinfo{year}{2023}\natexlab{}.
\newblock \showarticletitle{{CODA-Prompt}: Continual Decomposed Attention-Based Prompting for Rehearsal-Free Continual Learning}. In \bibinfo{booktitle}{\emph{Proceedings of the IEEE/CVF Conference on Computer Vision and Pattern Recognition}}. \bibinfo{publisher}{IEEE}, \bibinfo{pages}{11909--11919}.
\newblock
\urldef\tempurl%
\url{https://doi.org/10.1109/CVPR52729.2023.01146}
\showDOI{\tempurl}


\bibitem[\protect\citeauthoryear{Sun, Yang, Huang, Huang, Xu, Wang, Guo, Feng, Zhai, Yang, Yang, Jin, and Xu}{Sun et~al\mbox{.}}{2025}]%
        {shanghai_metroflow}
\bibfield{author}{\bibinfo{person}{Peiyan Sun}, \bibinfo{person}{Jinming Yang}, \bibinfo{person}{Zongyuan Huang}, \bibinfo{person}{Shaoyu Huang}, \bibinfo{person}{Shengyuan Xu}, \bibinfo{person}{Weipeng Wang}, \bibinfo{person}{Wenxuan Guo}, \bibinfo{person}{Yuting Feng}, \bibinfo{person}{Xi Zhai}, \bibinfo{person}{Tao Yang}, \bibinfo{person}{Xiaokang Yang}, \bibinfo{person}{Yaohui Jin}, {and} \bibinfo{person}{Yanyan Xu}.} \bibinfo{year}{2025}\natexlab{}.
\newblock \showarticletitle{Human Mobility Datasets in the Complex Metro System of Shanghai}.
\newblock \bibinfo{journal}{\emph{Scientific Data}}  \bibinfo{volume}{12} (\bibinfo{year}{2025}), \bibinfo{pages}{1061}.
\newblock
\urldef\tempurl%
\url{https://doi.org/10.1038/s41597-025-05416-8}
\showDOI{\tempurl}


\bibitem[\protect\citeauthoryear{Wang, Tan, Barman~Roy, and Ooi}{Wang et~al\mbox{.}}{2025}]%
        {wang2025dol}
\bibfield{author}{\bibinfo{person}{Chengxin Wang}, \bibinfo{person}{Gary Tan}, \bibinfo{person}{Swagato Barman~Roy}, {and} \bibinfo{person}{Beng~Chin Ooi}.} \bibinfo{year}{2025}\natexlab{}.
\newblock \showarticletitle{Distribution-Aware Online Learning for Urban Spatiotemporal Forecasting on Streaming Data}. In \bibinfo{booktitle}{\emph{Proceedings of the Thirty-Fourth International Joint Conference on Artificial Intelligence}}.
\newblock
\urldef\tempurl%
\url{https://doi.org/10.24963/ijcai.2025/372}
\showDOI{\tempurl}


\bibitem[\protect\citeauthoryear{Wang, Zhang, Su, and Zhu}{Wang et~al\mbox{.}}{2024}]%
        {wang2024clsurvey}
\bibfield{author}{\bibinfo{person}{Liyuan Wang}, \bibinfo{person}{Xingxing Zhang}, \bibinfo{person}{Hang Su}, {and} \bibinfo{person}{Jun Zhu}.} \bibinfo{year}{2024}\natexlab{}.
\newblock \showarticletitle{A Comprehensive Survey of Continual Learning: Theory, Method and Application}.
\newblock \bibinfo{journal}{\emph{IEEE Transactions on Pattern Analysis and Machine Intelligence}} \bibinfo{volume}{46}, \bibinfo{number}{8} (\bibinfo{year}{2024}), \bibinfo{pages}{5362--5383}.
\newblock
\urldef\tempurl%
\url{https://doi.org/10.1109/TPAMI.2024.3367329}
\showDOI{\tempurl}


\bibitem[\protect\citeauthoryear{Wang, Benavides-Prado, and Koh}{Wang et~al\mbox{.}}{2026}]%
        {wang2026scope}
\bibfield{author}{\bibinfo{person}{Yiwen Wang}, \bibinfo{person}{Diana Benavides-Prado}, {and} \bibinfo{person}{Yun~Sing Koh}.} \bibinfo{year}{2026}\natexlab{}.
\newblock \showarticletitle{Self-Regulating Prompt Expansion for Continual Learning}. In \bibinfo{booktitle}{\emph{Proceedings of the 32nd ACM SIGKDD Conference on Knowledge Discovery and Data Mining V. 2}}.
\newblock
\urldef\tempurl%
\url{https://doi.org/10.1145/3770855.3817717}
\showDOI{\tempurl}


\bibitem[\protect\citeauthoryear{Wang, Zhang, Lee, Zhang, Sun, Ren, Su, Perot, Dy, and Pfister}{Wang et~al\mbox{.}}{2022}]%
        {wang2022l2p}
\bibfield{author}{\bibinfo{person}{Zifeng Wang}, \bibinfo{person}{Zizhao Zhang}, \bibinfo{person}{Chen-Yu Lee}, \bibinfo{person}{Han Zhang}, \bibinfo{person}{Ruoxi Sun}, \bibinfo{person}{Xiaoqi Ren}, \bibinfo{person}{Guolong Su}, \bibinfo{person}{Vincent Perot}, \bibinfo{person}{Jennifer Dy}, {and} \bibinfo{person}{Tomas Pfister}.} \bibinfo{year}{2022}\natexlab{}.
\newblock \showarticletitle{Learning to Prompt for Continual Learning}. In \bibinfo{booktitle}{\emph{Proceedings of the IEEE/CVF Conference on Computer Vision and Pattern Recognition}}. \bibinfo{publisher}{IEEE}, \bibinfo{pages}{139--149}.
\newblock
\urldef\tempurl%
\url{https://doi.org/10.1109/CVPR52688.2022.00024}
\showDOI{\tempurl}


\bibitem[\protect\citeauthoryear{Wu, Pan, Long, Jiang, Chang, and Zhang}{Wu et~al\mbox{.}}{2020}]%
        {wu2020mtgnn}
\bibfield{author}{\bibinfo{person}{Zonghan Wu}, \bibinfo{person}{Shirui Pan}, \bibinfo{person}{Guodong Long}, \bibinfo{person}{Jing Jiang}, \bibinfo{person}{Xiaojun Chang}, {and} \bibinfo{person}{Chengqi Zhang}.} \bibinfo{year}{2020}\natexlab{}.
\newblock \showarticletitle{Connecting the Dots: Multivariate Time Series Forecasting with Graph Neural Networks}. In \bibinfo{booktitle}{\emph{Proceedings of the 26th ACM SIGKDD International Conference on Knowledge Discovery and Data Mining}}. \bibinfo{publisher}{Association for Computing Machinery}, \bibinfo{pages}{753--763}.
\newblock
\urldef\tempurl%
\url{https://doi.org/10.1145/3394486.3403118}
\showDOI{\tempurl}


\bibitem[\protect\citeauthoryear{Wu, Pan, Long, Jiang, and Zhang}{Wu et~al\mbox{.}}{2019}]%
        {wu2019graphwavenet}
\bibfield{author}{\bibinfo{person}{Zonghan Wu}, \bibinfo{person}{Shirui Pan}, \bibinfo{person}{Guodong Long}, \bibinfo{person}{Jing Jiang}, {and} \bibinfo{person}{Chengqi Zhang}.} \bibinfo{year}{2019}\natexlab{}.
\newblock \showarticletitle{Graph WaveNet for Deep Spatial-Temporal Graph Modeling}. In \bibinfo{booktitle}{\emph{Proceedings of the Twenty-Eighth International Joint Conference on Artificial Intelligence}}. \bibinfo{publisher}{International Joint Conferences on Artificial Intelligence Organization}, \bibinfo{pages}{1907--1913}.
\newblock
\urldef\tempurl%
\url{https://doi.org/10.24963/ijcai.2019/264}
\showDOI{\tempurl}


\bibitem[\protect\citeauthoryear{Ye and Bors}{Ye and Bors}{2025}]%
        {ye2025dynamic}
\bibfield{author}{\bibinfo{person}{Fei Ye} {and} \bibinfo{person}{Adrian~G. Bors}.} \bibinfo{year}{2025}\natexlab{}.
\newblock \showarticletitle{Online Continual Learning via Dynamic Expandable Recursive Model}. In \bibinfo{booktitle}{\emph{Proceedings of the 33rd ACM International Conference on Multimedia}}.
\newblock
\urldef\tempurl%
\url{https://doi.org/10.1145/3746027.3755284}
\showDOI{\tempurl}


\bibitem[\protect\citeauthoryear{Yu, Yin, and Zhu}{Yu et~al\mbox{.}}{2018}]%
        {yu2018stgcn}
\bibfield{author}{\bibinfo{person}{Bing Yu}, \bibinfo{person}{Haoteng Yin}, {and} \bibinfo{person}{Zhanxing Zhu}.} \bibinfo{year}{2018}\natexlab{}.
\newblock \showarticletitle{Spatio-Temporal Graph Convolutional Networks: A Deep Learning Framework for Traffic Forecasting}. In \bibinfo{booktitle}{\emph{Proceedings of the Twenty-Seventh International Joint Conference on Artificial Intelligence}}. \bibinfo{publisher}{International Joint Conferences on Artificial Intelligence Organization}, \bibinfo{pages}{3634--3640}.
\newblock
\urldef\tempurl%
\url{https://doi.org/10.24963/ijcai.2018/505}
\showDOI{\tempurl}


\bibitem[\protect\citeauthoryear{Zhai, Tian, Yan, Su, Qin, Jiang, Peng, and Zheng}{Zhai et~al\mbox{.}}{2026}]%
        {zhai2026step}
\bibfield{author}{\bibinfo{person}{Longlong Zhai}, \bibinfo{person}{Jiao Tian}, \bibinfo{person}{Feng Yan}, \bibinfo{person}{Lei Su}, \bibinfo{person}{Yanjun Qin}, \bibinfo{person}{Shaochen Jiang}, \bibinfo{person}{Chong Peng}, {and} \bibinfo{person}{Panpan Zheng}.} \bibinfo{year}{2026}\natexlab{}.
\newblock \showarticletitle{{STEP}: Stable Gradient Projection for Continual Learning}. In \bibinfo{booktitle}{\emph{Proceedings of the 2026 International Conference on Multimedia Retrieval}}.
\newblock
\urldef\tempurl%
\url{https://doi.org/10.1145/3805622.3810725}
\showDOI{\tempurl}


\bibitem[\protect\citeauthoryear{Zhang, Wen, Wang, Chen, Sun, Zhang, Wang, Jin, and Tan}{Zhang et~al\mbox{.}}{2023}]%
        {zhang2023onenet}
\bibfield{author}{\bibinfo{person}{Yi-Fan Zhang}, \bibinfo{person}{Qingsong Wen}, \bibinfo{person}{Xue Wang}, \bibinfo{person}{Weiqi Chen}, \bibinfo{person}{Liang Sun}, \bibinfo{person}{Zhang Zhang}, \bibinfo{person}{Liang Wang}, \bibinfo{person}{Rong Jin}, {and} \bibinfo{person}{Tieniu Tan}.} \bibinfo{year}{2023}\natexlab{}.
\newblock \showarticletitle{{OneNet}: Enhancing Time Series Forecasting Models under Concept Drift by Online Ensembling}. In \bibinfo{booktitle}{\emph{Advances in Neural Information Processing Systems}}, Vol.~\bibinfo{volume}{36}. \bibinfo{pages}{69949--69980}.
\newblock
\urldef\tempurl%
\url{https://doi.org/10.52202/075280-3066}
\showDOI{\tempurl}


\bibitem[\protect\citeauthoryear{Zhao}{Zhao}{2019}]%
        {dc_nova}
\bibfield{author}{\bibinfo{person}{L. Zhao}.} \bibinfo{year}{2019}\natexlab{}.
\newblock \bibinfo{title}{Traffic Flow Forecasting}.
\newblock \bibinfo{howpublished}{UCI Machine Learning Repository}.
\newblock
\urldef\tempurl%
\url{https://doi.org/10.24432/C57897}
\showDOI{\tempurl}
\newblock
\shownote{Dataset.}


\bibitem[\protect\citeauthoryear{Zhao and Shen}{Zhao and Shen}{2025}]%
        {zhao2025proceed}
\bibfield{author}{\bibinfo{person}{Lifan Zhao} {and} \bibinfo{person}{Yanyan Shen}.} \bibinfo{year}{2025}\natexlab{}.
\newblock \showarticletitle{Proactive Model Adaptation Against Concept Drift for Online Time Series Forecasting}. In \bibinfo{booktitle}{\emph{Proceedings of the 31st ACM SIGKDD Conference on Knowledge Discovery and Data Mining V. 1}}.
\newblock
\urldef\tempurl%
\url{https://doi.org/10.1145/3690624.3709210}
\showDOI{\tempurl}


\bibitem[\protect\citeauthoryear{Zhou, Wang, Ye, and Zhan}{Zhou et~al\mbox{.}}{2023}]%
        {zhou2023memo}
\bibfield{author}{\bibinfo{person}{Da-Wei Zhou}, \bibinfo{person}{Qi-Wei Wang}, \bibinfo{person}{Han-Jia Ye}, {and} \bibinfo{person}{De-Chuan Zhan}.} \bibinfo{year}{2023}\natexlab{}.
\newblock \showarticletitle{A Model or 603 Exemplars: Towards Memory-Efficient Class-Incremental Learning}. In \bibinfo{booktitle}{\emph{International Conference on Learning Representations}}.
\newblock
\urldef\tempurl%
\url{https://openreview.net/forum?id=S07feAlQHgM}
\showURL{%
\tempurl}


\end{thebibliography}

\end{document}